\documentclass{article}

\usepackage{microtype}
\usepackage{graphicx}
\usepackage{subcaption}
\usepackage{booktabs}
\usepackage{multirow}
\usepackage{array}
\usepackage{makecell}
\usepackage{enumitem}
\usepackage{float}
\usepackage{hyperref}

\usepackage[preprint]{icml2027}
\makeatletter
\ifdefined\ispreprint
  \renewcommand{\Notice@String}{\textit{Preprint.}}
\fi
\makeatother

\usepackage{iftex}
\ifXeTeX
  \usepackage[no-math]{fontspec}
\fi

\usepackage{amsmath}
\usepackage{amssymb}
\usepackage{mathtools}
\usepackage{amsthm}
\usepackage{bm}
\usepackage{algorithm}
\usepackage{algorithmic}
\usepackage[capitalize,noabbrev]{cleveref}

\theoremstyle{plain}

\theoremstyle{definition}

\theoremstyle{remark}

\icmltitlerunning{PreAct: Augmenting Robot-Use Agents with a Counterfactual Physical Reasoning Tool}

\begin{document}

\twocolumn[
  \icmltitle{PreAct: Augmenting Robot-Use Agents with a \\
    Counterfactual Physical Reasoning Tool}

  \icmlsetsymbol{equal}{*}
  \icmlsetsymbol{corr}{$\dagger$}

  \begin{icmlauthorlist}
    \icmlauthor{Jiachen Zhang}{ofai,pku,equal}
    \icmlauthor{Kexin Chen}{ofai,equal}
    \icmlauthor{Wei Cheng}{pku}
    \icmlauthor{Junlin Wu}{ofai}
    \icmlauthor{Binbin Chen}{ofai}
    \\
    \icmlauthor{Yongxiang Tang}{ofai}
    \icmlauthor{Jingyuan Zhang}{ofai}
    \icmlauthor{Yuyang Du}{ucsd,corr}
    \icmlauthor{Shentao Qin}{ofai,corr}
  \end{icmlauthorlist}

  \ificmlshowauthors
  \begin{center}
    \vspace{-0.05in}
    {\footnotesize\texttt{jiachenzhang0855@gmail.com, kexinchen0526@gmail.com, weicheng25@stu.pku.edu.cn}\\
    \texttt{jw3425@ic.ac.uk, cbbtoagi@gmail.com, tangyongxiang94@gmail.com}\\
    \texttt{jingyuanzhang@originflow.ai, yud058@ucsd.edu, shentaoqin@originflow.ai}}
  \end{center}
  \vspace{-0.12in}
  \fi

  \icmlaffiliation{ofai}{OriginFlow, Beijing, China}
  \icmlaffiliation{pku}{Peking University, Beijing, China}
  \icmlaffiliation{ucsd}{University of California, San Diego, La Jolla, CA, USA}

  \icmlcorrespondingauthor{Yuyang Du}{yud058@ucsd.edu}
  \icmlcorrespondingauthor{Shentao Qin}{shentaoqin@originflow.ai}
  \icmlkeywords{World Action Models, Robot Agents, Force Prediction, Counterfactual Reasoning, Contact-Rich Manipulation, LLM Tool Use}

  \vskip 0.20in
]
\printAffiliationsAndNotice{\icmlEqualContribution\textsuperscript{$\dagger$}Corresponding authors.\ }%
\begin{abstract}
Fine-grained manipulation is often decided by millimeters, yet robot-use agents built on large language models (LLMs) plan mainly from images and observe contact forces only after an action has failed.
We introduce PreAct, a counterfactual physical reasoning tool built on a force-enhanced world action model that equips an LLM planner with physical foresight before acting.
Given a proposed motion, PreAct predicts how contact forces and physical outcomes (such as jamming, slip, or obstructed motion) will change relative to holding still, so the planner can identify failure modes and refine the action before execution.
We pre-train visuo-tactile priors on $1{,}000$\,h of human demonstrations and transfer them into a single task-agnostic dual-arm model trained with scale-normalized objectives that prevent action-ignoring shortcuts.
At inference time, PreAct evaluates local action perturbations at low latency, calibrates force scale online to unseen contact stiffnesses, and uses uncertainty gating to regulate when counterfactual guidance modifies a proposed action.
Across five contact-rich bimanual tasks in RoboDojo, an LLM agent equipped with PreAct more than doubles average stage progress over vision alone ($20.8$ to $42.2$ out of $100$) and outperforms reactive force feedback ($24.1$) by $18.1$ points; on a physical dual-arm robot, it lifts task success from $30\%$ to $70\%$ over vision alone.
We will release our code, pre-trained models, and human visuo-tactile dataset.
\end{abstract}
\ificmlshowauthors\vfill\fi

\section{Introduction}
\label{sec:intro}

\begin{figure*}[t]
  \centering
  \includegraphics[width=0.96\textwidth]{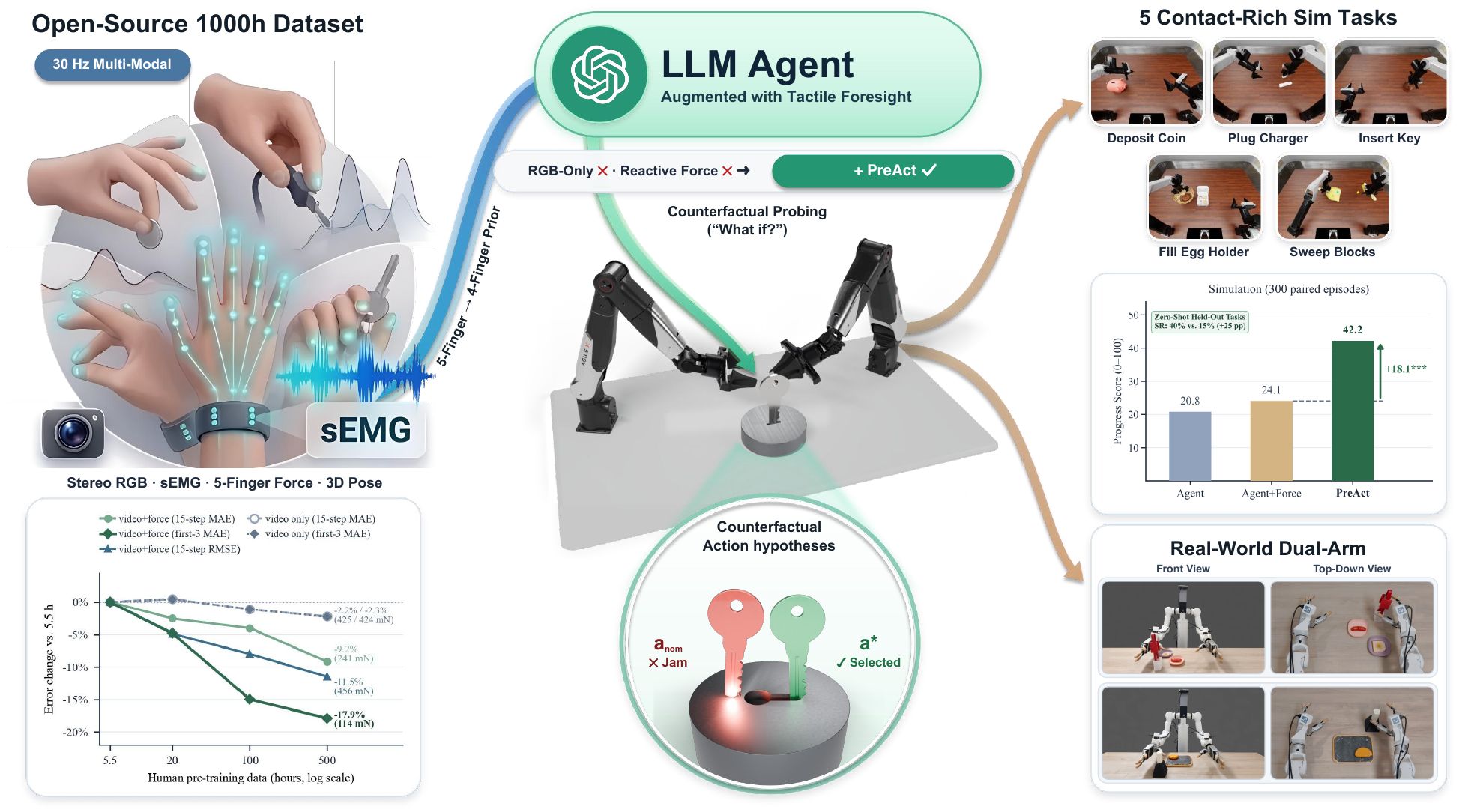}
  \caption{\textbf{Overview of PreAct.}
  \emph{Left:} Human visuo-tactile pre-training ($1{,}000$\,h; open-sourced) learns transferable five-finger force priors whose prediction error decreases monotonically with scale.
  \emph{Center:} Before acting, the LLM agent queries PreAct with online causal force calibration; predicted contact outcomes indicate that a proposed action $\mathbf{a}_{\text{nom}}$ would jam, so a revised alternative $\mathbf{a}^*$ is selected instead.
  \emph{Right:} Closed-loop evaluation across five contact-rich RoboDojo tasks and a physical five-finger dual-arm robot shows consistent gains over vision-only and reactive-force baselines ($42.2$ vs.\ $20.8$ and $24.1$ stage progress in simulation; $70\%$ vs.\ $30\%$ real-world task success).}
  \label{fig:teaser}
\end{figure*}

A lateral offset of a few millimeters or a rotation of a few degrees often separates clean mechanical engagement from a rigid jam.
When inserting a key, seating a power plug, dropping a coin through a narrow slot, or transferring an object between two arms, these failures appear in contact-force dynamics well before they become clear in RGB images~\citep{calandra2018more,lee2019making}.
Current robot-use agents powered by large language models (LLMs) decompose tasks, ground perception, and invoke motion primitives across broad domains~\citep{ahn2022saycan,huang2022inner,huang2023voxposer,liang2023code}, while vision-language-action policies map visual observations directly to actions~\citep{brohan2023rt2,kim2024openvla,black2024pi0}.
Most systems in both families still rely primarily on vision, with recent force-aware exceptions discussed in \cref{sec:related}.
Even when measured forces are fed back after each step in an LLM agent's observe--act--react loop, force sensing remains reactive: it only diagnoses a failure post hoc, reporting that a motion has already jammed rather than showing which nearby adjustment would have avoided it.
As a result, adding reactive force readings yields only modest gains ($20.8 \to 24.1$ stage progress in our evaluations; \cref{tab:main}).

Closing this gap requires counterfactual physical foresight: predicting how candidate motions alter contact forces and physical outcomes, and comparing those consequences before moving.
Building a force-predicting world model~\citep{finn2017deep,ha2018world,yang2024unisim,hafner2023dreamerv3} presents two fundamental learning obstacles.
First, force sequences are strongly autocorrelated over short horizons, so a predictor conditioned on rich sensory history can achieve low average error simply by extrapolating past forces while ignoring the candidate action.
This mirrors causal confusion and the copycat problem in imitation learning~\citep{dehaan2019causal,wen2020fighting}.
We refer to this failure mode as \emph{shortcut collapse}: forecasts look accurate on average yet remain nearly identical across distinct candidate actions, leaving the model unable to separate safe motions from jamming ones.
Second, multi-finger robot force data are expensive to collect, and contact stiffness varies widely across objects and tasks; models trained on narrow robot datasets therefore struggle to generalize across new contact geometries and stiffness regimes.

We introduce PreAct, a counterfactual physical reasoning tool built on a unified force-enhanced world action model (WAM) designed around both obstacles and integrated into an LLM-based robot-use agent under confidence control (\cref{fig:teaser}).
Unlike end-to-end WAMs such as FAWAM~\citep{he2026fawam} and ForceWAM~\citep{xu2026forcewam} that roll out one trajectory, PreAct evaluates arbitrary candidate motions on demand, predicting how contact forces and outcomes will change relative to holding still.
To overcome data scarcity, we pre-train visuo-tactile priors on $1{,}000$\,h of human demonstrations, where wearable sensing captures stereo video, 3D hand pose, and five-finger forces at a fraction of robot teleoperation cost.
We then transfer these priors into a single task-agnostic dual-arm model that combines prefix-causal latent rollouts and local contact-zone visual features with scale-normalized potential-outcome objectives, ensuring predictions remain sensitive to the proposed action.

To pair this world model with an unmodified LLM planner, we build a low-latency, confidence-controlled tool interface.
Online causal force calibration adapts force scale to unseen stiffnesses, local perturbation probing compares nearby alternatives, and an out-of-distribution (OOD) uncertainty gate regulates when counterfactual guidance intervenes versus deferring to the planner.

In closed-loop RoboDojo evaluations, PreAct resolves handover and tight-insertion bottlenecks where reactive force stalls, lifting average stage progress to $42.2$ versus $20.8$ for vision alone and $24.1$ for reactive force.
Without task-specific retraining, the same unified model transfers zero-shot to unseen contact-intensive tasks; adapted to a physical dual-arm robot with five-finger dexterous hands, it raises real-world task success from $30\%$ to $70\%$.

In summary, we make three main contributions:
\begin{itemize}[leftmargin=*,itemsep=1pt,topsep=2pt]
  \item \textbf{Counterfactual Force-Enhanced World Action Model (PreAct):} A single task-agnostic dual-arm model that predicts how contact forces and failure modes evolve relative to holding still, overcoming shortcut collapse via prefix-causal rollouts and scale-normalized potential-outcome objectives.
  \item \textbf{Confidence-Controlled WAM--LLM Agent Architecture:} A modular tool-use interface integrating PreAct with an unmodified LLM planner, combining low-latency perturbation probing, online causal force calibration, and OOD uncertainty gating to keep interventions reliable under distribution shift.
  \item \textbf{Open-Source Human Visuo-Tactile Dataset and Transferable Priors:} Transferable visuo-tactile priors pre-trained on $1{,}000$\,h of synchronized stereo video, 3D hand pose, and five-finger forces, along with the release of our dataset, code, and models.
\end{itemize}

\section{Related Work}
\label{sec:related}

\paragraph{World models and force-aware policies for manipulation.}
Learned dynamics models have long supported robotic planning, ranging from visual foresight and latent world models~\citep{finn2017deep,ha2018world,ebert2018visual,hafner2023dreamerv3} to large-scale video simulators and self-supervised visual predictors~\citep{du2023unipi,wu2024gr1,yang2024unisim,nvidia2025cosmos,assran2025vjepa2}.
Because these models forecast visual states alone, millimeter-scale misalignments that trigger rigid jamming or slip remain unobserved until visual failure has already occurred.
Recent works address contact dynamics by pairing high-frequency tactile control with diffusion or vision-language-action policies~\citep{xue2025rdp,yu2025forcevla}, incorporating touch into multi-task world models~\citep{higuera2026vtwm,zheng2026omnivta}, or coupling six-axis wrench prediction and inverse dynamics inside end-to-end world action models such as FAWAM~\citep{he2026fawam} and ForceWAM~\citep{xu2026forcewam}.
While effective for closed-loop trajectory tracking within learned policies, these formulations bind physical prediction to a specific low-level policy and roll out futures along a single planned action stream.
PreAct instead decouples contact physics into a task-agnostic counterfactual tool for a general-purpose LLM planner, evaluating arbitrary candidate perturbations against holding still before contact is committed.

\paragraph{Visuo-tactile learning and wearable human pre-training.}
Classical impedance control accommodates contact reactively through mechanical or programmed compliance~\citep{hogan1985impedance}, whereas visuo-tactile learning fuses optical or force sensors with vision to improve grasp stability and insertion~\citep{yuan2017gelsight,calandra2018more,lee2019making}.
Scaling such models across tasks is bottlenecked by the cost of multi-finger robot force collection.
Prior human-to-robot transfer methods pre-train visual encoders or co-train imitation policies on egocentric human video and 3D hand tracking~\citep{nair2022r3m,kareer2024egomimic}, while wearable wrist-sEMG benchmarks have focused primarily on kinematic hand pose estimation~\citep{salter2024emg2pose}.
We extend wearable human pre-training to $1{,}000$\,h of synchronized stereo video, 3D hand poses, and sEMG-estimated five-finger forces, yielding transferable contact priors that adapt across both two-pad parallel grippers and five-finger dexterous robot hands.

\paragraph{LLM robot-use agents and causal shortcut mitigation.}
Modular LLM agents plan manipulation by grounding skills in affordances, incorporating execution feedback, synthesizing control code, or acting directly as closed-loop runtime policies~\citep{ahn2022saycan,huang2022inner,huang2023voxposer,liang2023code,jia2026agp}.
Rather than modifying the high-level planner, we expose physical foresight as an on-demand tool via the Model Context Protocol~\citep{anthropic2024mcp} regulated by online uncertainty gating.
Training an action-conditioned force model on autocorrelated tactile histories directly confronts causal confusion and copycat shortcut learning, where sequential predictors match marginal statistics by extrapolating past observations while ignoring candidate actions~\citep{dehaan2019causal,geirhos2020shortcut,wen2020fighting}.
We overcome this collapse by supervising hold-referenced potential-outcome shifts~\citep{pearl2009causality} across successful and failed rollouts, paired at test time with shrinkage-gated online causal force calibration inspired by~\citet{james1961estimation}.

\section{Method}
\label{sec:method}

\begin{figure*}[t]
  \centering
  \includegraphics[width=0.96\textwidth]{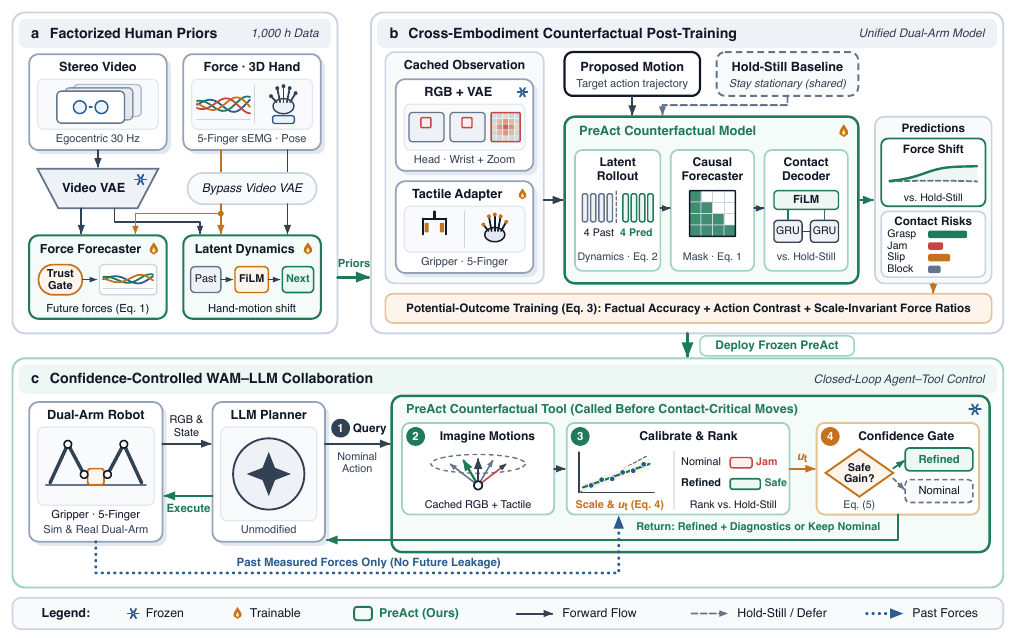}
  \caption{\textbf{Architecture and counterfactual reasoning pipeline of PreAct.}
  \textbf{(a) Factorized human priors.} Egocentric stereo video is encoded by a frozen causal video VAE while five-finger forces and 3D hand poses bypass pixel compression to train a visuo-tactile force forecaster and an action-conditioned latent dynamics model.
  \textbf{(b) Cross-embodiment counterfactual post-training.} Human priors transfer into a single task-agnostic dual-arm model combining tool-frame kinematics, local contact-zone visual patches, prefix-causal latent rollouts, and a FiLM-conditioned recurrent decoder trained on potential-outcome action effects.
  \textbf{(c) Confidence-controlled WAM--LLM collaboration.} Before executing a contact-critical primitive, the LLM planner queries PreAct: online causal force calibration adapts force scale and estimates out-of-distribution uncertainty $u_t$, gating whether counterfactual guidance refines the motion or defers to the planner.}
  \label{fig:framework}
\end{figure*}

We build upon a modular robot agent architecture in which a high-level LLM planner controls a bimanual robot through parameterized motion primitives.
At each planning turn, the planner inspects multi-view RGB images and robot state to propose a Cartesian pose or gripper primitive for the low-level controller, without access to the contact dynamics that primitive will trigger.
We leave the planner unchanged and interpose PreAct right before execution (\cref{fig:framework}).
Whenever the planner proposes a contact-critical motion, our tool interface generates nearby feasible trajectory candidates, queries PreAct to forecast how each candidate alters contact forces and failure modes relative to holding still, and returns a confidence-gated refinement alongside structured physical diagnostics.

At control step $t$, the robot maintains an $L$-step multimodal history $\mathcal{H}_t = (\mathbf{I}_{t-L+1:t}, \mathbf{q}_{t-L+1:t}, \mathbf{F}_{t-L+1:t})$ ($L = 30$), comprising multi-view RGB images $\mathbf{I}_\tau$, bimanual joint and gripper state $\mathbf{q}_\tau \in \mathbb{R}^{d_q}$, and $C$ non-negative tactile force channels $\mathbf{F}_\tau \in \mathbb{R}^{C}_{\ge 0}$ across both arms ($C = 4$ for two-pad parallel grippers; $C = 10$ for five-finger hands).
Given $\mathcal{H}_t$ and a candidate $H$-step trajectory $\mathbf{a}_{0:H-1} \in \mathbb{R}^{H \times d_q}$ ($H = 15$, $600$\,ms), PreAct predicts future contact forces $\hat{\mathbf{F}}_{0:H-1} \in \mathbb{R}^{H \times C}_{\ge 0}$, contact-event probabilities $\hat{\mathbf{P}}_{0:H-1}$ (stable opposing contact, contact onset, jamming, and slip), and per-arm compliance blockage $\hat{\mathbf{b}}_{0:H-1} \in \mathbb{R}^{H \times 2}_{\ge 0}$ (obstructed motion measured by tool-frame tracking deficit under contact resistance).
Making these forecasts reliable in closed loop rests on three principles: factorized human priors that avoid slow pixel generation, potential-outcome counterfactual training that defeats shortcut collapse, and online causal force calibration that adapts to unknown stiffnesses while gating uncertain interventions.

\subsection{Factorized Human Visuo-Tactile Priors}
\label{sec:pretrain}

Acquiring diverse multi-finger contact trajectories on physical robots is costly, whereas wearable human capture scales readily: we leverage $1{,}000$\,h of synchronized egocentric stereo video, 3D hand poses, and five-finger forces estimated via wrist surface electromyography (sEMG).
Because evaluating multiple counterfactual candidates per planning turn requires millisecond-scale rollouts, pixel-space video generation is impractical.
We therefore model dynamics in the latent space of a frozen Wan~2.1 causal video variational autoencoder (VAE)~\citep{wan2025wan21}, compressing recent stereo video into causal temporal latents while high-frequency force and pose histories bypass visual compression.

From passive human demonstrations, we factorize pre-training into two complementary priors (\cref{app:impl_pretrain}).
First, a \emph{visuo-tactile force forecaster} learns how contact forces evolve from recent sensory context.
Queries $q$ indexed by future step and finger attend separately to pooled visual memory $\mathbf{M}_{\text{vid}}$ and tactile history memory $\mathbf{M}_{\text{frc}}$, extracting $\mathbf{u}^{\text{vid}}_q$ and $\mathbf{u}^{\text{frc}}_q \in \mathbb{R}^d$ that fuse via a learned scalar trust gate $g_q \in (0,1)$:
\begin{equation}
  \begin{aligned}
    \mathbf{u}^{\text{fused}}_q &= \mathrm{LN}\big(g_q\,\mathbf{u}^{\text{frc}}_q + (1 - g_q)\,\mathbf{u}^{\text{vid}}_q\big), \\
    g_q &= \sigma\big(\mathrm{MLP}([\mathbf{u}^{\text{frc}}_q;\, \mathbf{u}^{\text{vid}}_q])\big),
  \end{aligned}
  \label{eq:gated_fusion}
\end{equation}
followed by a linear force readout trained with a Smooth-$\ell_1$ objective.
The scalar gate $g_q$ allows each query to weigh tactile persistence during sustained contact against visual cues prior to contact onset.

A passive force forecaster alone cannot predict how contact would change under a different motion.
We pair it with an \emph{action-conditioned latent dynamics model} that forecasts how visual latents shift under hand motion increments $\Delta\mathbf{a}_{\text{hand}} \in \mathbb{R}^4$, defined by 3D wrist translation and 1D thumb--index aperture change.
Conditioned on the current visual latent, hand state, and $\Delta\mathbf{a}_{\text{hand}}$, a lightweight residual network modulated via feature-wise linear modulation (FiLM)~\citep{perez2018film} predicts the latent transition $\Delta\mathbf{z}$.
Supervising only the final observed transition with a hard-negative action-ranking margin and exact zeroing at $\Delta\mathbf{a}_{\text{hand}} = \mathbf{0}$ prevents future leakage while ensuring action sensitivity.

\subsection{Potential-Outcome Post-training Across Embodiments}
\label{sec:posttrain}

We transfer these priors into a single task-agnostic dual-arm model without task identifiers or task-specific heads.
Each arm pairs the global head view with its wrist view, and linear adapters map robot tactile channels into the five-finger prior space.
To capture both global motion context and millimeter-scale contact clearances without repeated video encoding, a history encoder runs once per observation to cache context $\mathbf{c}_t$, pooled visual latents $\mathbf{z}_{\text{obs}}^{0:7}$, tactile memory, and high-resolution final-frame latents.
Using public Unified Robot Description Format (URDF) forward kinematics and camera extrinsics, each arm's tool center point (TCP) projects onto the high-resolution head and wrist latents to extract a local contact-zone visual patch.
All candidate trajectories evaluated at step $t$ reuse this cached representation.

For any candidate trajectory $\mathbf{a} \in \mathbb{R}^{H \times d_q}$ ($s \in \{0,\dots,H - 1\}$), analytical URDF forward kinematics maps joint targets into per-arm local tool-frame increments ($\mathbb{R}^3 \times \mathfrak{so}(3)$ pose deltas, grasp aperture, and local gravity), rendering alignment and insertion geometry invariant across workspace poses.
Extracting each arm's cumulative 3D TCP translation and 1D aperture change up to anchor steps $\tau_k \in \{0,3,7,11\}$ ($k \in \{1,\dots,4\}$) yields a 4D increment $\Delta\mathbf{a}_{\tau_k} \in \mathbb{R}^4$ directly aligned with the human wrist-and-pinch action space.
These increments drive latent residuals appended to the latest four observed latents, preserving the pre-trained $8$-step window:
\begin{equation}
  \begin{aligned}
    \tilde{\mathbf{Z}}(\mathbf{a}) &= \big[\mathbf{z}_{\text{obs}}^{4:7} \,\big|\, \tilde{\mathbf{z}}_{1:4}(\mathbf{a})\big], \\
    \tilde{\mathbf{z}}_k(\mathbf{a}) &= \mathbf{z}_{\text{obs}}^{7} + \tanh(\gamma_{\text{res}})\, m_{\tau_k}\,\Delta\mathbf{z}_k(\Delta\mathbf{a}_{\tau_k}),
  \end{aligned}
  \label{eq:cf_video}
\end{equation}
where $\gamma_{\text{res}}$ is a learned scalar gain and $m_{\tau_k} \in \{0,1\}$ masks stationary steps.
Evaluating the hold-still trajectory $\mathbf{a}_{\text{hold}}$ (fixing $\mathbf{q}_t$) through the same stream yields a matched baseline $\tilde{\mathbf{Z}}(\mathbf{a}_{\text{hold}})$.
Under a prefix-causal mask allowing step $s$ to attend to frame $k$ only when $s \ge \tau_k$, the force forecaster outputs candidate features $\hat{\mathbf{f}}_s(\mathbf{a})$ and hold-referenced differences $\Delta\hat{\mathbf{f}}_s(\mathbf{a}) = \hat{\mathbf{f}}_s(\mathbf{a}) - \hat{\mathbf{f}}_s(\mathbf{a}_{\text{hold}})$ via \cref{eq:gated_fusion}.
A FiLM-conditioned gated recurrent unit (GRU) decoder then fuses tool-frame kinematics, $(\hat{\mathbf{f}}_s, \Delta\hat{\mathbf{f}}_s)$, local visual patches, and current force $\mathbf{F}_t$ to predict log-force increments $\Delta\hat{\mathbf{y}}_s$, decoding $\hat{\mathbf{F}}_s(\mathbf{a}) = \exp([\log(1 + \mathbf{F}_t) + \Delta\hat{\mathbf{y}}_s]_+) - 1$ alongside $\hat{\mathbf{P}}_s(\mathbf{a})$ and $\hat{\mathbf{b}}_s(\mathbf{a})$.
By construction, predictions before step $s$ remain invariant to actions at steps $\ge s$.

Fitting the marginal distribution $\mathbf{F}_{t+1:t+H} \mid \mathcal{H}_t$ alone induces shortcut collapse because $\mathbf{F}_t$ dominates short-horizon variance.
Drawing on potential-outcome causal inference~\citep{pearl2009causality}, we supervise both factual outcomes and hold-referenced action effects $\Delta\hat{\mathbf{F}}(\mathbf{a}) = \hat{\mathbf{F}}(\mathcal{H}_t, \mathbf{a}) - \hat{\mathbf{F}}(\mathcal{H}_t, \mathbf{a}_{\text{hold}})$ across successful and failed rollouts:
\begin{equation}
  \mathcal{L} = \mathcal{L}_{\text{factual}} + \mathcal{L}_{\text{cf-contrast}} + \mathcal{L}_{\text{scale-rel}}.
  \label{eq:posttrain_loss}
\end{equation}
Here, $\mathcal{L}_{\text{factual}}$ supervises force, event, and blockage heads while randomly dropping $\mathbf{c}_t$ and $\mathbf{F}_{\le t}$ ($25\%$ joint masking) to curb history copying.
$\mathcal{L}_{\text{cf-contrast}}$ enforces action sensitivity through null-hold consistency in free space, ranking executed actions above mismatched swaps, and contrasting opposing local maneuvers from the same state.
$\mathcal{L}_{\text{scale-rel}}$ aligns diverse contact regimes without task IDs via anchor-relative log-force ratios $\log((F_s + c)/(F_t + c))$ (invariant to multiplicative stiffness scaling for $F \gg c$), opposing-contact force balance, and relative treatment-effect margins (\cref{app:impl_posttrain}).

\subsection{Confidence-Controlled WAM--LLM Collaboration}
\label{sec:deployment}

Before executing a contact-critical primitive, the LLM planner queries PreAct via the Model Context Protocol (MCP)~\citep{anthropic2024mcp} with a nominal motion $\mathbf{a}_{\text{nom}}$, an interaction intent, and a local search radius.
Using public URDF kinematics and collision checks~\citep{gilbert1988gjk}, the interface synthesizes a batch of feasible six-degree-of-freedom (6-DoF) perturbations $\{\mathbf{a}_i\}_{i=1}^K$ over the contact-engagement horizon around $\mathbf{a}_{\text{nom}}$.

When encountering objects of unfamiliar stiffness, a frozen force predictor can suffer systematic scale bias.
PreAct adapts online without future leakage or extra video encoding by hindcasting cached contexts from earlier in the episode against their realized forces $\mathbf{F}^{\text{meas}}$.
Fitting a bounded identity-centered affine ridge map $(\hat{a}, \hat{b})$ gated by positive-part shrinkage $\kappa \in [0,1]$, inspired by~\citet{james1961estimation} (\cref{app:impl_deploy}), produces calibrated force forecasts:
\begin{equation}
  \begin{aligned}
    \hat{\mathbf{F}}^{\text{cal}} &= \Big[\alpha\,\hat{\mathbf{F}} + \beta\,\min\!\Big(1, \frac{\hat{\mathbf{F}}}{f_{\text{gate}}}\Big)\Big]_+, \\
    \alpha &= 1 + \kappa(\hat{a} - 1), \qquad \beta = \kappa\hat{b},
  \end{aligned}
  \label{eq:tttc}
\end{equation}
where the soft threshold $f_{\text{gate}}$ preserves zero predictions in free space.
The same causal hindcast also quantifies epistemic reliability: its active-contact residual defines an online OOD uncertainty signal $u_t \ge 0$ for the current contact regime.

Evaluating $[\mathbf{a}_{\text{hold}}, \mathbf{a}_{\text{nom}}, \mathbf{a}_1, \dots, \mathbf{a}_K]$ in one batched pass yields calibrated potential-outcome shifts $\Delta\mathbf{F}_i = \hat{\mathbf{F}}^{\text{cal}}(\mathbf{a}_i) - \hat{\mathbf{F}}^{\text{cal}}(\mathbf{a}_{\text{hold}})$ and $\Delta\mathbf{P}_i = \hat{\mathbf{P}}(\mathbf{a}_i) - \hat{\mathbf{P}}(\mathbf{a}_{\text{hold}})$ that cancel static preloads.
A unified scale-normalized utility $U(\mathbf{a}_i)$ ranks candidates by rewarding opposing-contact gain and force balance while penalizing jamming, slip, force surges, and blockage; if all initial probes are predicted to jam, an expanded planar ring widens the search in translation and yaw while maintaining tool orientation (\cref{app:impl_deploy}).
Rather than modifying the proposed action unconditionally, PreAct subjects the best candidate $\mathbf{a}^* = \arg\max_i U(\mathbf{a}_i)$ to an uncertainty-monotone acceptance gate:
\begin{equation}
  U(\mathbf{a}^*) - U(\mathbf{a}_{\text{nom}}) \ge \gamma_0 + \psi(u_t),
  \label{eq:ug_gate}
\end{equation}
where $\gamma_0 > 0$ is a base margin and $\psi(u_t) \ge 0$ grows monotonically with $u_t$ (\cref{app:impl_deploy}).
When \cref{eq:ug_gate} holds, the tool returns the refined motion $\mathbf{a}^*$ together with structured counterfactual diagnostics for execution; under elevated OOD uncertainty, the higher threshold retains $\mathbf{a}_{\text{nom}}$ and defers to the LLM planner.

\section{Experiments}
\label{sec:experiments}

\begin{table*}[t]
  \caption{\textbf{Closed-loop bimanual manipulation on RoboDojo} ($20$ paired initial layouts per task). We report terminal task success rate (SR, \%) and four-stage physical progress (Prog., $0$--$100$; \cref{app:benchmark}). \textbf{PreAct} runs a single task-agnostic model across all five tasks. Bottom row shows paired gains over reactive force feedback (computed from unrounded means; two-sided Wilcoxon signed-rank test on Prog., $^{***}p < 0.001$).}
  \label{tab:main}
  \centering
  \small
  \setlength{\tabcolsep}{3.6pt}
  \begin{tabular}{ll cc cc cc cc cc cc}
    \toprule
    & & \multicolumn{2}{c}{Deposit Coin} & \multicolumn{2}{c}{Sweep Blocks} & \multicolumn{2}{c}{Plug Charger} & \multicolumn{2}{c}{Fill Egg Holder} & \multicolumn{2}{c}{Insert Key} & \multicolumn{2}{c}{\textbf{Average}} \\
    \cmidrule(lr){3-4}\cmidrule(lr){5-6}\cmidrule(lr){7-8}\cmidrule(lr){9-10}\cmidrule(lr){11-12}\cmidrule(lr){13-14}
    Method & Tactile Mode & SR & Prog. & SR & Prog. & SR & Prog. & SR & Prog. & SR & Prog. & SR & Prog. \\
    \midrule
    Agent-RGB          & None                 & 40          & 43.8          & 0          & 0.0           & 5           & 33.7          & 0 & 12.5          & 0 & 14.3          & 9.0           & 20.8 \\
    Agent-Force        & Reactive             & 50          & 50.0          & 0          & 0.0           & 5           & 35.7          & 0 & 21.6          & 0 & 13.3          & 11.0          & 24.1 \\
    \textbf{PreAct}    & \textbf{Counterfactual} & \textbf{55} & \textbf{53.8} & \textbf{5} & \textbf{35.5} & \textbf{10} & \textbf{46.9} & 0 & \textbf{29.7} & 0 & \textbf{45.0} & \textbf{14.0} & \textbf{42.2} \\
    \midrule
    \multicolumn{2}{l}{$\Delta$ vs.\ Agent-Force} & $+5$ & $+3.8$ & $+5$ & $+35.5^{***}$ & $+5$ & $+11.3$ & $0$ & $+8.1$ & $0$ & $+31.8^{***}$ & $+3.0$ & $+18.1^{***}$ \\
    \bottomrule
  \end{tabular}
\end{table*}

We evaluate PreAct across five contact-rich bimanual simulation benchmarks, physical dual-arm robot deployment with five-finger dexterous hands, controlled zero-shot transfer to unseen tasks, and scaling analyses across human pre-training and multi-task post-training.

\subsection{Experimental Setup}
\label{sec:exp_setup}

\paragraph{Tasks and hardware platforms.}
In simulation, we evaluate five contact-rich bimanual tasks from RoboDojo~\citep{chen2026robodojo} on a dual-arm ARX~X5 robot in Isaac Sim~\citep{mittal2023orbit}: \emph{Deposit Coin} (guiding a thin coin into a narrow slot), \emph{Sweep Blocks} (handing over a broom to sweep cubes into a dustpan), \emph{Plug Charger} (seating a two-prong plug into a tight outlet), \emph{Fill Egg Holder} (placing four fragile eggs into molded cups before closing the lid), and \emph{Insert Key} (passing a key between grippers and aligning it with a lock keyway).
Beyond in-domain evaluation across these five tasks, we assess zero-shot generalization in two settings: holding out a core task from post-training (training on the remaining four tasks and testing zero-shot on the excluded task), and running the five-task model directly on four additional unseen RoboDojo tasks (\emph{Fill Pen Holder}, \emph{Stack Bowls}, \emph{Swap Blocks}, and \emph{Build Tower}).
For physical validation, we deploy on a dual-arm robot equipped with five-finger LinkerHand~L25 dexterous hands and ten-channel finger force sensing.

\paragraph{Compared agents and metrics.}
All simulation agents share the same high-level LLM planner (GPT-6.1-Sol), identical motion primitives, official benchmark step limits, and the same $20$ paired initial layouts per task without privileged object state.
\textbf{Agent-RGB} plans solely from multi-view RGB images and robot proprioception.
\textbf{Agent-Force} appends measured contact forces to the planner's observation after each executed action.
\textbf{PreAct} equips the agent with our unified task-agnostic counterfactual world model for pre-execution motion probing and turn-level contact diagnostics (full system configurations in \cref{app:agents}).
We report terminal task \textbf{Success Rate (SR, \%)} under official benchmark completion and tool-use rules, alongside four-stage physical \textbf{Stage Progress (Prog., 0--100)} tracking grasp or tool pickup (M1), alignment or bimanual handover (M2), contact insertion or seating (M3), and terminal completion (M4; rubric in \cref{app:benchmark}, statistical tests in \cref{app:results}).

\subsection{Closed-Loop Manipulation in Simulation}
\label{sec:exp_closedloop}

\begin{figure}[t]
  \centering
  \includegraphics[width=0.92\columnwidth]{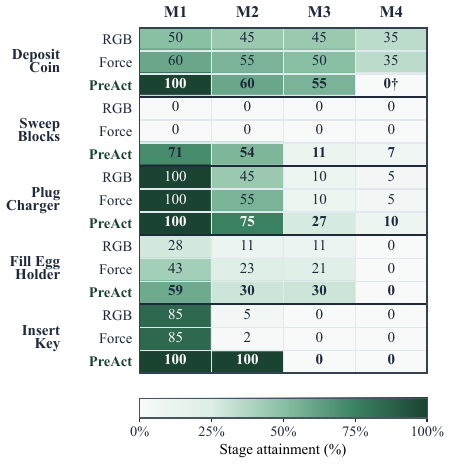}
  \caption{\textbf{Stage-by-stage attainment (\%)} across the five RoboDojo tasks. M1: grasp or tool pickup; M2: alignment or handover; M3: contact insertion or seating; M4: full release at terminal state (\cref{tab:app_spec}). $^{\dagger}$On \emph{Deposit Coin}, RoboDojo ends the episode as soon as the coin enters the slot ($55\%$ SR), while the fingers remain partially closed around the slot to guide the drop rather than opening fully for M4.}
  \label{fig:milestones}
\end{figure}

\paragraph{Counterfactual foresight vs.\ reactive force feedback.}
As shown in \cref{tab:main}, appending measured forces after execution (\textbf{Agent-Force}) improves only slightly over vision alone, raising average stage progress from $20.8$ to $24.1$ ($11.0\%$ vs.\ $9.0\%$ SR).
Once a plug has already caught on an outlet rim or a key has slipped mid-handover, post-hoc force readings arrive too late to recover alignment.
Probing candidate adjustments before committing to contact allows \textbf{PreAct} to more than double average progress over vision alone to $42.2$ ($+18.1$ points over Agent-Force, $p < 10^{-6}$), improving performance on every task ($14.0\%$ average SR).
Moreover, this single task-agnostic model matches the closed-loop performance of five separately trained task-specific specialists (\cref{app:results}) without task identifiers or per-task checkpoints.

\paragraph{Where physical foresight resolves contact bottlenecks.}
\cref{fig:milestones} shows that these gains concentrate at contact transitions where visual pose estimates lack millimeter precision.
During bimanual handovers such as \emph{Insert Key}, vision-only and reactive-force planners routinely open the donor gripper before the receiving fingers establish firm opposing force, succeeding on at most $5\%$ of transfers (M2).
Checking predicted opposing-contact gain against holding still before release brings \emph{Insert Key} handover to $100\%$ ($45.0$ vs.\ $13.3$ progress).
The same pre-release contact check raises \emph{Deposit Coin} pickup to $100\%$ ($55\%$ terminal SR) and supports reliable broom pickup and transfer on \emph{Sweep Blocks} ($71\%$ M1 and $54\%$ M2 vs.\ $0\%$).
During tight-clearance insertion, testing local planar and yaw offsets prior to pressing downward nearly triples deep prong engagement on \emph{Plug Charger} (M3: $27\%$ vs.\ $10\%$, doubling terminal SR to $10\%$) and increases fragile egg seating on \emph{Fill Egg Holder} (M3: $30\%$ vs.\ $21\%$).
Across the benchmark, PreAct modifies $26.9\%$ of queried motions when jamming or unstable contact is predicted and leaves safe nominal motions unchanged, with a median server-side query latency of $47.2$\,ms (\cref{app:results}).

\subsection{Real-World Dual-Arm Deployment}
\label{sec:exp_real}

\begin{table}[t]
  \caption{\textbf{Real-world dual-arm manipulation} on a physical robot with five-finger LinkerHand~L25 hands ($10$ matched initial poses per method; \cref{app:real}).}
  \label{tab:real}
  \centering
  \small
  \setlength{\tabcolsep}{9pt}
  \begin{tabular}{lcc}
    \toprule
    Physical Task & Agent-RGB & \textbf{PreAct} \\
    \midrule
    Plug Charger & $30\%$ ($3/10$) & $\mathbf{70\%}$ ($\mathbf{7/10}$) \\
    \bottomrule
  \end{tabular}
\end{table}

On physical hardware, we post-train PreAct with ten-channel finger-force adapters on $100$ real-world demonstrations of \emph{Plug Charger} (\cref{fig:teaser}, \cref{app:real}).
Across $10$ matched initial charger and outlet poses (\cref{tab:real}), \textbf{PreAct} more than doubles task success from $30\%$ ($3/10$) for Agent-RGB to $70\%$ ($7/10$).
Vision-only executions often stall when slight in-hand rotation causes the prongs to catch on the faceplate and tilt the plug under downward motion.
Counterfactual probing anticipates the asymmetric finger-force spike before pressing down and shifts the wrist laterally into the socket opening; remaining failures occur mainly when an off-center initial grasp exceeds the local wrist adjustment range.

\subsection{Zero-Shot Generalization and Controlled Tool Ablation}
\label{sec:exp_causal}

\paragraph{Isolating world-model guidance on unseen contact tasks.}
A central question is how much closed-loop improvement comes strictly from PreAct's physical predictions when all surrounding agent components are held fixed, and whether those predictions transfer zero-shot to unseen tasks.
\cref{tab:causal} compares \textbf{w/ PreAct} against a strictly matched control (\textbf{w/o PreAct}) that runs the identical agent configuration, visual inputs, and system prompts while withholding only PreAct's output (\cref{app:agents}).
Across all four unseen contact-intensive tasks (\cref{tab:causal}, top), enabling PreAct improves performance, raising average progress from $42.9$ to $55.6$ ($+12.6$) and terminal success from $27.5\%$ to $42.5\%$.
Holding out \emph{Plug Charger} or \emph{Deposit Coin} from post-training and transferring zero-shot from the remaining four tasks lifts terminal success from $0\%$ to $20\%$ and from $30\%$ to $60\%$ ($15.0\%$ to $40.0\%$ combined).
Evaluated directly on novel object geometries, the five-task model nearly triples narrow-slot insertion progress on \emph{Fill Pen Holder} ($7.5$ to $21.0$, $p = 0.020$) and raises \emph{Stack Bowls} success from $80\%$ to $90\%$.

\begin{table}[t]
  \caption{\textbf{Controlled tool ablation on unseen tasks} ($10$ paired initial layouts per task). Both conditions run the exact same planner, visual inputs, and system prompts; \emph{w/o PreAct} withholds only the world model's predictions (\cref{app:agents}). $^{\dagger}$Held-out core task evaluated zero-shot after training on the remaining four core tasks (four-stage progress; additional unseen tasks report native RoboDojo progress, \cref{app:results}). $^{*}p < 0.05$ (two-sided Wilcoxon).}
  \label{tab:causal}
  \centering
  \footnotesize
  \setlength{\tabcolsep}{1.5pt}
  \begin{tabular}{lccccc}
    \toprule
    \multirow{2}{*}{Unseen Task} & \multicolumn{2}{c}{w/o PreAct} & \multicolumn{2}{c}{\textbf{w/ PreAct}} & \multirow{2}{*}{$\Delta$Prog.} \\
    \cmidrule(lr){2-3}\cmidrule(lr){4-5}
    & SR & Prog. & SR & Prog. & \\
    \midrule
    \multicolumn{6}{l}{\emph{Contact-Intensive Unseen Tasks ($40$ paired trials):}} \\
    Plug Charger$^{\dagger}$  & 0  & 41.2 & \textbf{20} & \textbf{54.8} & $+13.5$ \\
    Deposit Coin$^{\dagger}$  & 30 & 40.0 & \textbf{60} & \textbf{55.0} & $+15.0$ \\
    Fill Pen Holder           & 0  & 7.5  & 0           & \textbf{21.0} & $+13.5^{*}$ \\
    Stack Bowls               & 80 & 83.0 & \textbf{90} & \textbf{91.5} & $+8.5$ \\
    \textbf{Contact-Rich Mean} & 27.5 & 42.9 & \textbf{42.5} & \textbf{55.6} & $\mathbf{+12.6}$ \\
    \midrule
    \multicolumn{6}{l}{\emph{Collision-Free Block Rearrangement ($20$ paired trials):}} \\
    Swap Blocks               & \textbf{100} & \textbf{100.0} & 60 & 60.0 & $-40.0$ \\
    Build Tower               & \textbf{30}  & \textbf{45.0}  & 0  & 18.0 & $-27.0$ \\
    \textbf{Free-Space Mean}  & \textbf{65.0} & \textbf{72.5} & 30.0 & 39.0 & $-33.5$ \\
    \bottomrule
  \end{tabular}
\end{table}

\paragraph{Collision-free block rearrangement.}
By contrast, pure block rearrangement (\emph{Swap Blocks} and \emph{Build Tower}; \cref{tab:causal}, bottom) depends on long-horizon symbolic sequencing rather than sub-millimeter contact compliance.
In these collision-free tasks, the planner rarely needs local contact refinement, and turn-level contact diagnostics attached to planning turns (\cref{app:agents,app:results}) distract multi-step sequencing rather than aiding execution.
This contrast points to a clear design rule: tactile world-model feedback should remain silent during free-space transit and engage only on active contact queries.

\subsection{Action Sensitivity and Scaling Laws}
\label{sec:exp_scaling}

\paragraph{Action sensitivity vs.\ shortcut collapse.}
We next test directly whether PreAct avoids the shortcut collapse discussed in \cref{sec:intro} when isolated from the LLM planner.
Across $2{,}860$ held-out test segments from unseen layouts of the five core tasks, we check whether predicted forces match ground-truth measured forces more closely under the actually executed action than under a mismatched action taken from another trajectory of the same task.
An action-blind predictor that simply extrapolates force history scores at the $50\%$ chance level; our unified model identifies the executed action $92.1\%$ of the time on average, reaching $99.1\%$ on \emph{Plug Charger} and $94.9\%$ on \emph{Insert Key} ($1.07$\,N mean force error; per-task results in \cref{app:offline}).

\begin{figure}[t]
  \centering
  \includegraphics[width=0.95\columnwidth]{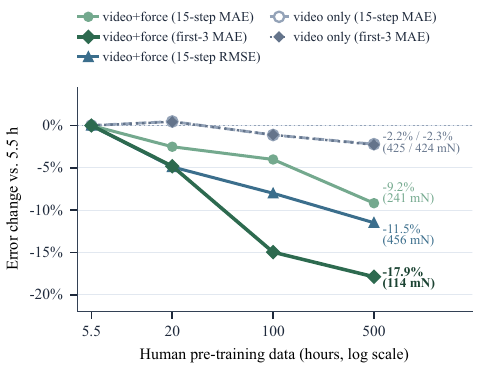}
  \caption{\textbf{Scaling human visuo-tactile pre-training} of the force forecaster across evaluated checkpoints ($5.5$--$500$\,h) on $157{,}447$ decontaminated human test segments at $30$\,Hz (15-step $= 500$\,ms, first-3 $= 100$\,ms; curves show error change relative to $5.5$\,h, with absolute $500$\,h error annotated). Vision-only forecasting plateaus above $423$\,mN, whereas video-and-force pre-training improves monotonically with data scale.}
  \label{fig:pretrain}
\end{figure}

\paragraph{Scaling human pre-training and multi-task post-training.}
Force foresight improves consistently with both human pre-training volume and robot task diversity.
Across the human pre-training checkpoints evaluated in \cref{fig:pretrain} ($157{,}447$ decontaminated segments; \cref{app:pretrain}), predicting force from video alone hits an observability ceiling, improving by only $2.2\%$ across nearly two orders of magnitude more data and plateauing above $423$\,mN because millimeter pressure shifts are invisible in pixels.
Conditioning on both video and tactile history scales monotonically with data volume, lowering $15$-step ($500$\,ms) force error to $241.1$\,mN and $3$-step ($100$\,ms) error by $17.9\%$ to $114.1$\,mN.
Robot post-training follows a similar scaling trend (\cref{app:offline}): expanding the unified model from $1$ to $5$ to $12$ training tasks at fixed model size cuts force error on five strictly unseen tasks ($8{,}202$ segments) by $50.2\%$ ($2.23 \to 1.54 \to 1.11$\,N) and lifts action discrimination from $81.4\%$ to $90.3\%$.
Holding out \emph{Plug Charger} across the same task pools ($1$, $4$, and $11$ training tasks) reduces zero-shot raw force error by $76.5\%$ ($3.24 \to 0.76$\,N; $3.10 \to 0.74$\,N with online causal force calibration).
Online calibration provides its largest gain when training diversity is low ($-0.27$\,N at $4$ tasks) and naturally shrinks toward the identity map as task coverage grows.

\section{Conclusion}
\label{sec:conclusion}

We introduced PreAct, a counterfactual physical reasoning tool built on a force-enhanced world action model that gives LLM-based robot-use agents physical foresight before contact.
By transferring visuo-tactile priors from $1{,}000$\,h of human demonstrations into a single task-agnostic dual-arm model trained with scale-normalized potential-outcome objectives, PreAct overcomes action-ignoring shortcut collapse and forecasts how candidate motions shift contact forces and failure risks before execution.
Coupled with an unmodified LLM planner through online causal force calibration and uncertainty gating, PreAct more than doubles closed-loop stage progress over vision alone across five bimanual tasks in RoboDojo ($20.8$ to $42.2$, $+18.1$ over reactive force feedback), transfers zero-shot to unseen contact-intensive tasks, and lifts real-world task success from $30\%$ to $70\%$ on a physical dual-arm robot with five-finger dexterous hands.

\paragraph{Limitations.}
Several practical limitations remain.
Expanding post-training across robot platforms still requires curating synchronized force trajectories, both to balance clean demonstrations with informative contact failures and to standardize noisy force readings across heterogeneous grippers and multi-finger hands.
At the hardware level, normal force channels capture contact balance and axial resistance, but lack the tangential shear and torque sensing needed for actions such as turning an inserted key.
Moreover, as observed on collision-free block rearrangement, surfacing turn-level contact diagnostics during pure free-space planning can distract multi-step sequencing, motivating stricter gating that keeps the tool silent outside active contact phases.

\section*{AI Use Statement}
An LLM serves as the high-level planner in all evaluated agents (\cref{sec:exp_setup}).
LLM-based assistants also aided code development and text editing; all technical claims, experiments, and final text were verified by the authors.

\section*{Impact Statement}
This paper advances machine learning for contact-rich robotic manipulation, with potential benefits for assistive and industrial automation.
Human wearable recordings were collected from consenting participants and de-identified prior to release (\cref{app:pretrain}), and safe physical robot deployment incorporates collision checks, jam penalties, and uncertainty gates.
We do not foresee other societal consequences that must be specifically highlighted.

\bibliography{references}
\bibliographystyle{icml2027}

\newpage
\appendix
\onecolumn
\counterwithin{table}{section}
\counterwithin{figure}{section}
\counterwithin{equation}{section}

\begin{center}
  {\Large\bfseries Appendix}
\end{center}

\noindent
\cref{app:impl} provides architecture hyperparameters, potential-outcome training objectives, online causal force calibration equations, and scale-normalized candidate utilities.
\cref{app:agents,app:benchmark} document the evaluated agent configurations, benchmark task specifications, and four-stage physical progress rubric.
\cref{app:results} reports complete closed-loop simulation tables, stage-by-stage attainment, paired statistical tests, runtime telemetry, and controlled unseen-task ablations.
\cref{app:offline,app:pretrain,app:real} detail per-task action sensitivity, multi-task robot scaling ($1 \to 5 \to 12$ tasks), human visuo-tactile pre-training, and the physical dual-arm robot setup.

\section{Implementation Details}
\label{app:impl}

\cref{tab:app_hparams} summarizes the architecture, optimization, and inference hyperparameters of PreAct across pre-training, cross-embodiment post-training, and closed-loop deployment.

\begin{table}[htbp]
  \caption{Hyperparameters of PreAct across human pre-training, unified post-training, and online deployment.}
  \label{tab:app_hparams}
  \centering
  \small
  \begin{tabular}{ll>{\raggedleft\arraybackslash}p{6.6cm}}
    \toprule
    Stage & Hyperparameter & Value \\
    \midrule
    Shared backbone & Video tokenizer (frozen) & Wan~2.1 causal video VAE \\
           & History window / latent steps / HR final-frame grid & $L{=}30$ frames ($29$-frame VAE clip, $8$ latent steps; $45{\times}80$ grid) \\
           & Local contact-zone visual patch / forecast horizon & Dual-view $7{\times}7$ TCP patch; $H{=}15$ steps ($600$\,ms at $25$\,Hz) \\
    \midrule
    Visuo-tactile force & Parameters / hidden width & $198.6$K / $d{=}64$ \\
    forecaster & Visual tokens / tactile tokens / forecast queries & $256$ / $150$ / $75$ ($15\text{ steps} \times 5\text{ fingers}$) \\
           & Tactile encoder / Fourier periods & $2$-layer temporal + $1$-layer cross-finger; $\{0.5, 1, 2, 4\}$ \\
           & Human pre-training corpus & $1{,}000$\,h wearable visuo-tactile corpus (scaling evaluated on $5.5$--$500$\,h checkpoints, $20$ epochs) \\
    \midrule
    Action-conditioned & Parameters / architecture & $297.7$K; $3$ FiLM residual conv blocks, zero-initialized output \\
    latent dynamics & Action-ranking / zero-motion weights & $\lambda_{\text{rank}}{=}0.20$, $\lambda_{\text{zero}}{=}1.0$ ($20$\,h paired wrist-motion subset) \\
    \midrule
    Kinematic history & Auxiliary backbone & $309.2$K $2$-layer Transformer retained in history encoder (auxiliary diffusion proposal head~\citep{song2021ddim} disabled during nominal probing) \\
    \midrule
    Unified post-training & Total fine-tuned parameters / decoder & $3.10$M; $128$-D cached context $\mathbf{c}_t$, $2$-layer FiLM-GRU (width $192$) \\
           & Bimanual state / force channels & $\mathbf{q}_\tau \in \mathbb{R}^{14}$ ($6$ joint rad + $1$ normalized aperture/arm); $C \in \{4, 10\}$ \\
           & Learning rates (transferred priors / new heads) & $1.5{\times}10^{-5}$ / $3.2{\times}10^{-4}$ (cosine decay, $1$-epoch warmup, grad clip $1.0$) \\
           & Contrastive weights ($\mathcal{L}_{\text{cf-contrast}}$) & $\lambda_{\text{hold}}{=}0.35$, $\lambda_{\text{swap}}{=}0.35$, $\lambda_{\text{local}}{=}0.30$ \\
           & Scale-normalized weights ($\mathcal{L}_{\text{scale-rel}}$) & $\lambda_{\text{rel}}{=}0.22$, $\lambda_{\text{bal}}{=}0.25$, $\lambda_{\text{cf}}{=}0.22$ \\
           & Masking / EMA decay / schedule & $0.25$ joint $(\mathbf{c}_t, \mathbf{F}_{\le t})$ dropout ($0.20$ patch dropout); EMA $0.996$; $16$--$18$ epochs \\
           & Opposing-contact label ($250$\,Hz substeps) & Both opposing pads $> 0.50$\,N for $\ge 2/10$ physics substeps \\
    \midrule
    Online deployment & Causal force calibration & $f_{\text{cap}}{=}25$\,N, $f_{\text{gate}}{=}0.25$\,N, $\nu_a{=}\nu_b{=}20$, $\tau_0{=}2.0$\,N, $n_0{=}12$, $(\hat{a},\hat{b}){\in}[0.35,2.20]{\times}[-4,4]$ \\
           & Episode hindcast buffer & Up to $8$ cached contexts, recency decay $0.85$, $0$ extra VAE calls \\
           & Candidate perturbation probes & $r{=}3.5$\,mm ($\pm 4.5^\circ$); expanded $8$-probe planar ring ($1.85r$, $1.80\theta$ XY+yaw) \\
           & Uncertainty gate $\psi(u_t)$ & $0.045\,\min([u_t{-}1.8]_+/2.25,\, 2.0)$ ($+0.04$ on expanded ring); jam/blockage rescue bypass \\
           & Server-side query latency (median / IQR / mean) & $47.2$\,ms / $32.3$--$185.7$\,ms / $486$\,ms ($134$ live queries, bf16 CUDA) \\
    \bottomrule
  \end{tabular}
\end{table}

\subsection{Factorized Human Visuo-Tactile Priors}
\label{app:impl_pretrain}

\paragraph{Visuo-tactile force forecaster.}
Pooled causal Wan-VAE latents from the stereo cameras are projected to width $d{=}64$ with learnable temporal, spatial, modality, and camera embeddings ($256$ visual tokens).
Thirty-frame five-finger force histories are encoded using standardized magnitudes, first-order temporal differences, and multi-period Fourier features without hard thresholding ($150$ tactile tokens).
Seventy-five queries indexed by future horizon step and finger attend separately to visual and tactile memories and fuse via the scalar trust gate $g_q$ in \cref{eq:gated_fusion}.
To isolate the contribution of tactile conditioning during pre-training (\cref{fig:pretrain}), we train matched \texttt{video+force} and \texttt{video-only} variants on identical data manifests.

\paragraph{Action-conditioned latent dynamics.}
Conditioned on the final observed stereo latent $\mathbf{z}_{\text{obs}}^{7}$, current hand state, five-finger force, hand-side and view embeddings, horizon index $k \in \{1,\dots,4\}$, and 4D hand motion increment $\Delta\mathbf{a}_{\text{hand}}$ (3D wrist translation and 1D thumb--index aperture change), three FiLM-modulated residual convolutional blocks predict the latent shift $\Delta\hat{\mathbf{z}}_k$.
We supervise transitions at the end of each observed clip using a combination of Huber and cosine reconstruction losses, a hard-negative action-ranking margin ($\lambda_{\text{rank}}{=}0.20$), and an exact zero-motion penalty $\|\Delta\hat{\mathbf{z}}(\Delta\mathbf{a}_{\text{hand}}{=}\mathbf{0})\|$ ($\lambda_{\text{zero}}{=}1.0$).

\subsection{Cross-Embodiment Counterfactual Post-training}
\label{app:impl_posttrain}

\paragraph{Unified dual-arm interface and local contact-zone patches.}
Robot control histories ($25$\,Hz) align to the $30$\,Hz pre-trained temporal grid via causal backward-hold lookup.
Per-arm tactile channels are log-compressed as $\log(1 + \mathbf{F})$ and projected linearly into the five-finger prior space ($2 \to 5$ per arm for parallel grippers; $5 \to 5$ per arm for five-finger hands).
The history encoder invokes the frozen Wan-VAE on the full clip for pooled temporal latents and on the final $9$ frames at high spatial resolution ($45{\times}80$).
Using public URDF forward kinematics (with an $18$\,mm tool-tip offset) and calibrated camera extrinsics (accounting for the $640{\times}480 \to 640{\times}360$ aspect resize), each arm's TCP projects onto the head and wrist feature maps to sample dual-view $7{\times}7$ local contact-zone patches augmented with 3D viewing rays.
The FiLM-GRU decoder outputs future channel forces $\hat{\mathbf{F}}_s$, four contact-event probabilities $\hat{\mathbf{P}}_s$ (opposing contact, unloaded contact onset, preload-aware jamming, and grasp slip), and velocity-compensated per-arm compliance blockage $\hat{\mathbf{b}}_s \in \mathbb{R}^2_{\ge 0}$ (mm of tool-frame tracking deficit after subtracting free-space proportional-derivative velocity lag $k_{\text{PD}}{=}0.1135$).
Exact numerical prefix invariance is verified under deterministic evaluation across matched batch shapes.

\paragraph{Potential-outcome loss terms.}
Expanding \cref{eq:posttrain_loss}, post-training minimizes $\mathcal{L} = \mathcal{L}_{\text{factual}} + \mathcal{L}_{\text{cf-contrast}} + \mathcal{L}_{\text{scale-rel}}$:
\begin{enumerate}[leftmargin=*,itemsep=1pt,topsep=2pt]
  \item \textbf{Factual supervision with history masking ($\mathcal{L}_{\text{factual}}$):} Combines log-force and linear-force Smooth-$\ell_1$ regression with binary cross-entropy on contact-event heads and Huber regression on compliance blockage, while jointly masking $(\mathbf{c}_t, \mathbf{F}_{\le t})$ with probability $0.25$ ($0.20$ on local visual patches) so the decoder cannot rely solely on force persistence.
  \item \textbf{Counterfactual action contrast ($\mathcal{L}_{\text{cf-contrast}}$):} Sums three terms: (i) free-space hold consistency ($\lambda_{\text{hold}}{=}0.35$), penalizing nonzero force shifts when holding stationary with open jaws in free space ($\min q_{\text{grip}} > 0.60$, $\max\mathbf{F}_t < 0.05$\,N); (ii) mismatched-action swap ranking ($\lambda_{\text{swap}}{=}0.35$), requiring the executed trajectory to fit realized forces better than tool-frame trajectories transplanted from other episodes; and (iii) local physical contrast ($\lambda_{\text{local}}{=}0.30$), separating opposing local maneuvers from the same state (grasp closure vs.\ holding open, and jammed motion vs.\ a $-3.5$\,mm axial relief retraction).
  \item \textbf{Scale-normalized relational supervision ($\mathcal{L}_{\text{scale-rel}}$):} Aligns heterogeneous object stiffnesses without task identifiers via: (i) anchor-relative log-force ratios $\tilde{d}_s(\mathbf{F}) = \log((\mathbf{F}_s + c)/(\mathbf{F}_t + c))$ with $c{=}0.25$\,N ($\lambda_{\text{rel}}{=}0.22$), combining step-wise $\tilde{d}_s$ ($0.50$), log-force velocity ($0.30$), and late-horizon mean/peak $\tilde{d}_s$ ($0.20$); (ii) opposing-contact force balance ($\lambda_{\text{bal}}{=}0.25$), supervising $r_{\text{bal}}^{\text{train}} = \min(F_0,F_1)/(\max(F_0,F_1)+0.25)$ ($0.50$), signed pad asymmetry $(F_0-F_1)/(F_0+F_1+0.25)$ ($0.25$), and $\log(1+\min(F_0,F_1))$ ($0.25$); and (iii) relative treatment-effect margins ($\lambda_{\text{cf}}{=}0.22$), enforcing pairwise ranking on relative force ratios, balance, blockage, and hold-referenced force shifts $\hat{\mathbf{F}}(\mathbf{a}) - \hat{\mathbf{F}}(\mathbf{a}_{\text{hold}})$.
\end{enumerate}
For zero-shot transfer to low-stiffness objects (evaluated on held-out \emph{Deposit Coin} in \cref{tab:causal}), we additionally apply preloaded force-scale augmentation with probability $0.40$ on active preloaded windows ($\max\mathbf{F}_{\le t} \ge 1.5$\,N and $\max\mathbf{F}_t \ge 1.5$\,N), scaling historical and future forces by $\eta_i \sim \mathrm{LogUniform}[\eta_{\text{lo}, i}, 1.35]$ with $\eta_{\text{lo}, i} = \max(0.30,\, 0.60/\max\mathbf{F}_t,\, 0.60/\min_{s \in \mathcal{S}^+_i} F_{\text{bi}, s})$ whenever $\eta_{\text{lo}, i} < 1.35 - 10^{-3}$ ($\mathcal{S}^+_i = \{s : F_{\text{bi}, s} > 0.25\,\text{N}\}$), keeping active opposing-contact labels above the $0.50$\,N threshold.

\subsection{Online Causal Force Calibration and Scale-Normalized Utilities}
\label{app:impl_deploy}

\paragraph{Shrinkage-gated online causal force calibration.}
Let $\{(\hat{F}_j, F^{\text{meas}}_j, w_j)\}$ denote capped ($\le 25$\,N) hindcast pairs gathered strictly from earlier steps of the current episode across up to $8$ cached contexts (exponential recency weight $0.85$; before completed windows accumulate, a causal self-hindcast reuses the first $4$ causal Wan-VAE latent steps of the current history at zero extra video-encoding cost).
Using smooth active-contact weights $w_{\text{eff}, j} = w_j \frac{\max(\hat{F}_j, F^{\text{meas}}_j)}{\max(\hat{F}_j, F^{\text{meas}}_j) + f_{\text{gate}}}$ ($f_{\text{gate}}{=}0.25$\,N, $n_{\text{eff}} = \sum_j w_{\text{eff}, j}$) and zero-preserving offset basis $g(\hat{F}) = \min(1, \hat{F}/f_{\text{gate}})$, we solve the closed-form $2{\times}2$ identity-centered weighted ridge regression shared across tactile channels:
\begin{equation}
  (\hat{a}, \hat{b}) = \operatorname{clip}_{[0.35, 2.20] \times [-4, 4]} \arg\min_{(a, b)} \sum_j w_{\text{eff}, j}\big(a\,\hat{F}_j + b\,g(\hat{F}_j) - F^{\text{meas}}_j\big)^2 + \lambda_a (a - 1)^2 + \lambda_b b^2,
  \label{eq:ridge_cal}
\end{equation}
with $\lambda_a = \nu_a \max(\overline{\hat{F}^2}_w, 4.0\,\text{N}^2)$ and $\lambda_b = \nu_b$.
Positive-part shrinkage $\kappa \in [0, 1]$ gates the affine update toward the identity map $(1, 0)$ whenever raw hindcast error is already small, effective sample size is low, or the affine fit fails to improve weighted hindcast MAE:
\begin{equation}
  \kappa = \Big[1 - \frac{\tau_0^2}{\mathrm{MSE}_{\text{raw}} + 10^{-6}}\Big]_+ \cdot \frac{n_{\text{eff}}}{n_{\text{eff}} + n_0} \cdot \min\!\bigg(1,\; 2.5\,\Big[\frac{\mathrm{MAE}_{\text{raw}} - \mathrm{MAE}_{\hat{a},\hat{b}}}{\mathrm{MAE}_{\text{raw}} + 10^{-6}}\Big]_+\bigg),
  \label{eq:tttc_kappa}
\end{equation}
producing $\alpha = 1 + \kappa(\hat{a} - 1)$ and $\beta = \kappa\hat{b}$ in \cref{eq:tttc}.
Across held-out validation trajectories, this causal calibration incurs zero future leakage, preserves free-space zero predictions ($\le 1.3{\times}10^{-5}$\,N drift), reduces zero-shot force MAE by $15.8\%$ on $4$-task held-out \emph{Plug Charger} ($1.739 \to 1.465$\,N) and $15.7\%$ on unaugmented $4$-task held-out \emph{Deposit Coin} ($2.005 \to 1.690$\,N), leaves in-domain $5$-task error unchanged ($1.072 \to 1.069$\,N), and yields an active-contact hindcast residual $u_t$ that separates unseen from in-domain contact regimes at $0.818$ AUROC.

\paragraph{Scale-normalized intent utilities and uncertainty gate.}
For each candidate $\mathbf{a}_i$, let late-horizon statistics be aggregated over the contact-engagement tail $\mathcal{S}_{\text{late}}$ ($s \in \{9,\dots,14\}$ with lookahead probing; $\{7,\dots,14\}$ otherwise): mean opposing-contact probability $\bar{p}_{\text{act}}$ and hold-referenced gain $\Delta\bar{p}_{\text{act}}$, contact-onset peak $\bar{p}_{\text{on}}$, minimum opposing force $\bar{F}_{\text{bi}}$ (N), opposing-pad Dice balance $\rho_{\text{bal}} = \frac{2\min(\bar{F}_0,\bar{F}_1)}{\bar{F}_0 + \bar{F}_1 + 10^{-4}}\mathbb{I}[\bar{F}_0 + \bar{F}_1 > 0.05]$, unilateral pad load ratio $r_{\text{uni}} = F_{\text{uni}}/(\bar{F}_{\text{sum}} + 0.5)$, log force-surge ratio $r_{\text{surge}} = \log(1 + \Delta F_{\text{surge}}/F_{\text{ref}})$, pad eccentricity ratio $r_{\text{ecc}} = \Delta F_{\text{ecc}}/(\bar{F}_{\text{sum}} + 0.5)$, peak jam/slip probabilities $(p_{\text{jam}}, p_{\text{slip}})$ and hold-referenced increases $(\Delta p_{\text{jam}}^{\text{late}}, \Delta p_{\text{jam}}^{\text{pk}})$, late compliance blockage $b_{\text{late}}$ (mm) and hold-referenced increase $\Delta b$, clamped joint-limit margin $m_{\text{kin}} \in [0, 0.4]$ (rad), pre-contact bump force $F_{\text{bump}}$ (N), and motion-magnitude/overload regularizers $\psi_{\text{reg}} = 0.0035(\sqrt{d_{xy}^2 + 0.25 d_z^2} + 0.35 d_{\text{rot}})$ ($d_{xy}, d_z$ in mm, $d_{\text{rot}}$ in deg), $\psi_{\text{hover}}$, and $\psi_{\text{sev}} = 0.08[F_{\max} - 25]_+$.
With weights frozen identically across all tasks, the primary grasp and insertion utilities are:
\begin{align*}
  U_{\text{grasp}} &= 2.0\bar{p}_{\text{act}} + 0.8\Delta\bar{p}_{\text{act}} + 0.85\rho_{\text{bal}} + 0.4\bar{p}_{\text{on}} + 0.15\min(\log(1{+}\bar{F}_{\text{bi}}), 2) + 0.08 m_{\text{kin}} \\
                   &\quad - (0.85 p_{\text{jam}} + 0.45\Delta p_{\text{jam}}^{\text{pk}} + 0.70 p_{\text{slip}} + 0.40 r_{\text{uni}}) - 0.12 F_{\text{bump}} - 0.08\min(b_{\text{late}}, 8) - \psi_{\text{reg}} - \psi_{\text{sev}}, \\
  U_{\text{insert}} &= 1.3\bar{p}_{\text{act}} + 0.65\rho_{\text{bal}} + 0.10\min(\log(1{+}\bar{F}_{\text{bi}}), 2) + 0.22 m_{\text{kin}} + \psi_{\text{seat}} - 1.40 p_{\text{slip}} - \psi_{\text{hover}} - \psi_{\text{reg}} - \psi_{\text{sev}} \\
                    &\quad - (0.75 p_{\text{jam}} + 1.0\Delta p_{\text{jam}}^{\text{late}} + 0.60\Delta p_{\text{jam}}^{\text{pk}} + 0.25 r_{\text{surge}} + 0.35 r_{\text{ecc}}) - (0.28\min(b_{\text{late}},8) + 0.12\min([\Delta b]_+, 8)),
\end{align*}
where $\psi_{\text{seat}} = 0.0075\min(|z_{\text{off}}|, 12)$ rewards compliant downward seating and analogous frozen utilities cover bimanual handover, pre-grasp alignment, and supported release.
In \cref{eq:ug_gate}, accepting $\mathbf{a}^* \neq \mathbf{a}_{\text{nom}}$ requires $U(\mathbf{a}^*) - U(\mathbf{a}_{\text{nom}}) \ge \gamma_0 + 0.04\,\mathbb{I}[\text{expanded ring}] + 0.045\min([u_t - 1.8]_+/2.25, 2.0)$ ($\gamma_0 = 0.02$), bypassed only when $\mathbf{a}_{\text{nom}}$ is kinematically infeasible or when $\mathbf{a}^*$ yields a decisive jam or blockage rescue ($p_{\text{jam}}(\mathbf{a}_{\text{nom}}) - p_{\text{jam}}(\mathbf{a}^*) \ge 0.20$ or $b_{\text{late}}(\mathbf{a}_{\text{nom}}) - b_{\text{late}}(\mathbf{a}^*) \ge 1.5$\,mm).
Across all $134$ live closed-loop queries in the five-task benchmark, online calibration activates on $64/134$ ($47.8\%$) queries; unexpanded single-pass queries complete in $38.6$\,ms median server-side latency, while expanded two-ring queries ($29/134$) complete in $93.5$\,ms median (overall median $47.2$\,ms, IQR $32.3$--$185.7$\,ms, $90$th percentile $2.17$\,s when cold-cache Wan-VAE encoding is triggered).

\section{Agent Configurations}
\label{app:agents}

\cref{tab:app_agents} lists the exact sensory inputs and tool components of every evaluated simulation agent.
All agents use the same high-level LLM planner (\texttt{GPT-6.1-Sol}, deterministic decoding with temperature $0$), identical Cartesian and gripper motion primitives, official RoboDojo episode step limits, and identical paired initial scene layouts.
In the controlled tool ablation (\textbf{w/o PreAct} vs.\ \textbf{w/ PreAct}, \cref{sec:exp_causal}), both conditions run the exact same agent wrapper, system prompts, $2{\times}$ wrist crops, safety checks, and internal PreAct forward pass; \textbf{w/o PreAct} withholds only the world model's predictions and turn-level contact diagnostics from the planner (verified zero leaked tokens across all $60$ paired layouts, $120$ episodes).

\begin{table}[htbp]
  \caption{Comparison of evaluated simulation agent configurations and the strictly matched \emph{w/o vs.\ w/ PreAct} ablation control. \checkmark: enabled; ---: absent.}
  \label{tab:app_agents}
  \centering
  \footnotesize
  \setlength{\tabcolsep}{4.0pt}
  \begin{tabular}{lcccc}
    \toprule
    System Component & Agent-RGB & Agent-Force & w/o PreAct & \textbf{w/ PreAct} \\
    \midrule
    LLM planner (\texttt{GPT-6.1-Sol}), primitives, official step limits & \checkmark & \checkmark & \checkmark & \checkmark \\
    Head and dual-wrist RGB views + bimanual proprioception & \checkmark & \checkmark & \checkmark & \checkmark \\
    Measured contact forces appended after action execution & --- & \checkmark & \checkmark & \checkmark \\
    $2{\times}$ wrist contact crops, tool-use reminders, safety checks & --- & --- & \checkmark & \checkmark \\
    PreAct forward pass executed (matched compute \& cache) & --- & --- & \checkmark & \checkmark \\
    PreAct counterfactual refinements \& diagnostics to planner & --- & --- & --- & \checkmark \\
    \bottomrule
  \end{tabular}
\end{table}

\section{Benchmark and Evaluation Protocol}
\label{app:benchmark}

\paragraph{Four-stage physical progress rubric.}
To resolve fine-grained physical progress on long-horizon bimanual tasks where sub-millimeter terminal errors yield binary zero success, a read-only trajectory evaluator scores four physical sub-stages M1--M4 totaling $0$--$100$ points per episode (\cref{tab:app_spec}).
On $75$ pre-evaluation validation trajectories ($35$ official successes, $40$ failures), every official success scores $100$ and every failure scores below $100$.
During live closed-loop evaluation on \emph{Deposit Coin}, RoboDojo terminates immediately upon coin entry into the slot while PreAct guides the drop with a $12$\,mm partial gripper aperture rather than opening both grippers fully; those successful episodes therefore receive $75$ points (M1--M3 without dual-open M4), making Stage Progress a conservative lower bound on PreAct's performance on \emph{Deposit Coin} (crediting official successes with M4 would raise PreAct's \emph{Deposit Coin} progress from $53.8$ to $67.5$ and five-task mean progress from $42.2$ to $44.9$).
For the four additional unseen RoboDojo tasks evaluated in \cref{sec:exp_causal}, we use native RoboDojo task progress under their official step limits (\emph{Fill Pen Holder}: $1{,}100$; \emph{Stack Bowls}: $800$; \emph{Swap Blocks}: $700$; \emph{Build Tower}: $1{,}050$).

\begin{table}[htbp]
  \caption{Four-stage physical progress definitions ($25$\,Hz control; a stable ``hold'' requires $\ge 8$ frames with opposing pad force $\ge 0.25$\,N and positional drift $\le 20$\,mm, or $\le 18/22/25$\,mm on Coin/Plug/Sweep) and official RoboDojo episode step limits.}
  \label{tab:app_spec}
  \centering
  \resizebox{\textwidth}{!}{%
    \begin{tabular}{lll>{\raggedright\arraybackslash}p{3.1cm}>{\raggedright\arraybackslash}p{3.3cm}>{\raggedright\arraybackslash}p{3.2cm}>{\raggedright\arraybackslash}p{3.1cm}}
      \toprule
      Task & Step Limit & Stage Weights & M1 (grasp / tool pickup) & M2 (alignment / handover) & M3 (insertion / seating) & M4 (terminal release) \\
      \midrule
      Deposit Coin & $300$ & 25/25/25/25 & Lift $\ge 8$\,cm and hold (drift $\le 18$\,mm) & Above slot (XY $\le 18$\,mm, $z{\in}[85,155]$\,mm, tilt $\le 25^\circ$) & Coin edge crosses slot plane ($3$\,mm margin) & Settled inside box with both grippers open \\
      Sweep Blocks & $1{,}000$ & 25/25/25/25 & Broom sweeps $\ge 1$ cube w/o hand-pick ($10$); L$\to$R handover ($25$) & Non-picked cubes swept $\ge 25$\,mm by brush & Swept cubes cross dustpan lip & Swept cubes retained inside flat pan \\
      Plug Charger & $400$ & 20/20/35/25 & Lift $\ge 5$\,cm and hold & Above outlet (XY $\le 20$\,mm, tilt/yaw $\le 20^\circ$) & Aligned (XY $\le 12$\,mm), linear depth credit $3$--$15$\,mm & Released at depth $\ge 15$\,mm, upright, settled \\
      Fill Egg Holder & $700$ & 25/25/25/25 & Distinct eggs lifted $\ge 5$\,cm ($/4$) & Eggs placed into distinct cups ($/4$) & Eggs seated prior to lid closure ($/4$) & All four eggs seated and lid closed $\ge 90\%$ \\
      Insert Key & $300$ & 15/30/35/20 & Lift $\ge 5$\,cm and hold & Receiver grasp ($+10$); donor clears, receiver holds ($30$) & Tip aligned ($+15$); insertion depth $\ge 20$\,mm ($35$) & Clockwise rotation $\ge 20^\circ$ inside lock cylinder \\
      \bottomrule
    \end{tabular}%
  }
\end{table}

\paragraph{Tool-use compliance and statistical protocol.}
Identical task tool-use rules apply across all evaluated agents: lifting any block $\ge 40$\,mm directly with the gripper fingers ($\le 55$\,mm pad proximity for $\ge 4$ frames) rather than sweeping with the broom invalidates \emph{Sweep Blocks}; closing the carton lid over empty cups or lifting the carton base invalidates \emph{Fill Egg Holder}; and \emph{Insert Key} insertion credit (M3) requires completing the bimanual handover (M2).
Rule-violating episodes receive $0$ SR and $0$ Stage Progress in the main benchmark (unscreened raw values are reported alongside in \cref{tab:app_full,tab:app_milestones}); under this identical rule, \textbf{PreAct (Unified)} is penalized on $4$ \emph{Sweep Blocks} and $2$ \emph{Fill Egg Holder} episodes ($94.0\%$ overall compliance).
All paired comparisons match episodes by (task, seed, layout) and report exact two-sided Wilcoxon signed-rank $p$-values~\citep{wilcoxon1945individual} alongside $10{,}000$-resample paired bootstrap $95\%$ confidence intervals~\citep{efron1993bootstrap}.

\section{Complete Closed-Loop Simulation Results}
\label{app:results}

\cref{tab:app_full} presents the complete five-task closed-loop benchmark across \textbf{Agent-RGB}, \textbf{Agent-Force}, five separately trained \textbf{PreAct (Per-Task)} specialists, and our single shared \textbf{PreAct (Unified)} model, together with unscreened values prior to tool-use rule enforcement.
\cref{tab:app_milestones,tab:app_stats,tab:app_runtime} report unscreened stage attainment, exact paired statistical tests, and per-episode runtime telemetry.
\cref{tab:app_causal_full} details the paired bootstrap statistics for all unseen-task controlled tool ablations (\cref{sec:exp_causal}).

\begin{table}[htbp]
  \caption{Complete closed-loop RoboDojo benchmark ($n{=}20$ paired layouts per task, $100$ episodes per agent). Entries report SR (\%) / Stage Progress ($0$--$100$); rightmost column reports raw values before tool-use compliance screening for PreAct (Unified).}
  \label{tab:app_full}
  \centering
  \small
  \setlength{\tabcolsep}{3.5pt}
  \begin{tabular}{lccccc}
    \toprule
    Task ($n{=}20$) & Agent-RGB & Agent-Force & PreAct (Per-Task) & \textbf{PreAct (Unified)} & Unscreened Unified \\
    \midrule
    Deposit Coin    & 40 / 43.75     & 50 / 50.00     & \textbf{70} / \textbf{62.50} & 55 / 53.75           & 55 / 53.75 \\
    Sweep Blocks    & 0 / 0.00$^{a}$ & 0 / 0.00$^{a}$ & 0 / \textbf{40.44}           & \textbf{5} / 35.50   & 10 / 47.04 \\
    Plug Charger    & 5 / 33.72      & 5 / 35.65      & \textbf{10} / \textbf{51.96} & \textbf{10} / 46.90  & 10 / 46.90 \\
    Fill Egg Holder & 0 / 12.50      & 0 / 21.56      & 0 / 22.81                    & 0 / \textbf{29.69}   & 0 / 31.25 \\
    Insert Key      & 0 / 14.25      & 0 / 13.25      & 0 / 42.50                    & 0 / \textbf{45.00}   & 0 / 45.00 \\
    \midrule
    \textbf{All 5 Tasks ($n{=}100$)} & 9.0 / 20.84  & 11.0 / 24.09 & \textbf{16.0} / \textbf{44.04} & 14.0 / 42.17 & 15.0 / 44.79 \\
    Tool-Use Compliance (\%)         & 70.0         & 73.0         & 95.0                           & 94.0         & --- \\
    \textbf{Zero-Violation Tasks ($n{=}60$)$^{b}$} & 15.0 / 30.57 & 18.3 / 32.97 & \textbf{26.7} / \textbf{52.32} & 21.7 / 48.55 & 21.7 / 48.55 \\
    \bottomrule
  \end{tabular}
  \vskip 0.03in
  \raggedright\footnotesize{$^{a}$On \emph{Sweep Blocks}, Agent-RGB and Agent-Force grasped blocks directly with the grippers rather than sweeping with the broom ($0\%$ tool-use compliance; unscreened terminal state attainment $75\%$/$85\%$, broom-stage progress $0.75$/$2.31$). $^{b}$Three tasks with $100\%$ compliance across all agents (\emph{Deposit Coin}, \emph{Plug Charger}, and \emph{Insert Key}).}
\end{table}

\begin{table}[htbp]
  \caption{Unscreened stage attainment (\%) per task (Agent-RGB / Agent-Force / PreAct Unified; \cref{fig:milestones} plots compliance-screened values). $^{\dagger}$On \emph{Deposit Coin}, episodes terminate immediately upon slot entry ($55\%$ SR) before dual-open M4.}
  \label{tab:app_milestones}
  \centering
  \small
  \begin{tabular}{lcccc}
    \toprule
    Task & M1 & M2 & M3 & M4 \\
    \midrule
    Deposit Coin    & 50.0 / 60.0 / \textbf{100.0} & 45.0 / 55.0 / \textbf{60.0} & 45.0 / 50.0 / \textbf{55.0} & \textbf{35.0} / \textbf{35.0} / 0.0$^{\dagger}$ \\
    Sweep Blocks    & 0.0 / 5.0 / \textbf{82.0} & 1.0 / 2.2 / \textbf{69.8} & 1.0 / 1.0 / \textbf{20.8} & 1.0 / 1.0 / \textbf{15.6} \\
    Plug Charger    & \textbf{100.0} / \textbf{100.0} / \textbf{100.0} & 45.0 / 55.0 / \textbf{75.0} & 9.9 / 9.7 / \textbf{26.9} & 5.0 / 5.0 / \textbf{10.0} \\
    Fill Egg Holder & 42.5 / 53.8 / \textbf{62.5} & 18.8 / 26.2 / \textbf{31.2} & 15.0 / 23.8 / \textbf{31.2} & 0.0 / 0.0 / 0.0 \\
    Insert Key      & 85.0 / 85.0 / \textbf{100.0} & 5.0 / 1.7 / \textbf{100.0} & 0.0 / 0.0 / 0.0 & 0.0 / 0.0 / 0.0 \\
    \midrule
    Average         & 55.5 / 60.8 / \textbf{88.9} & 23.0 / 28.0 / \textbf{67.2} & 14.2 / 16.9 / \textbf{26.8} & 8.2 / 8.2 / 5.1 \\
    \bottomrule
  \end{tabular}
\end{table}

\begin{table}[htbp]
  \caption{Paired Stage Progress differences of \textbf{PreAct (Unified)} with $10{,}000$-resample paired bootstrap $95\%$ confidence intervals and exact two-sided Wilcoxon signed-rank $p$-values.}
  \label{tab:app_stats}
  \centering
  \footnotesize
  \setlength{\tabcolsep}{4.5pt}
  \begin{tabular}{lll}
    \toprule
    Benchmark Subset & $\Delta$ vs.\ Agent-Force (95\% CI; $p$) & $\Delta$ vs.\ Agent-RGB (95\% CI; $p$) \\
    \midrule
    Deposit Coin ($n{=}20$)    & $+3.75$ ($[-22.50, +30.00]$; $0.818$) & $+10.00$ ($[-11.25, +31.25]$; $0.417$) \\
    Sweep Blocks ($n{=}20$)    & $+35.50$ ($[+25.23, +46.65]$; $3.1{\times}10^{-5}$) & $+35.50$ ($[+25.08, +46.54]$; $3.1{\times}10^{-5}$) \\
    Plug Charger ($n{=}20$)    & $+11.25$ ($[-1.53, +24.12]$; $0.142$) & $+13.18$ ($[+1.07, +25.56]$; $0.051$) \\
    Fill Egg Holder ($n{=}20$) & $+8.12$ ($[-3.75, +19.69]$; $0.196$) & $+17.19$ ($[+7.19, +27.19]$; $0.0046$) \\
    Insert Key ($n{=}20$)      & $+31.75$ ($[+29.50, +34.50]$; $1.9{\times}10^{-6}$) & $+30.75$ ($[+27.00, +34.50]$; $3.8{\times}10^{-6}$) \\
    \midrule
    All five tasks ($n{=}100$) & $+18.08$ ($[+10.74, +25.02]$; $1.0{\times}10^{-6}$) & $+21.32$ ($[+15.07, +27.37]$; $1.0{\times}10^{-10}$) \\
    Zero-violation subset ($n{=}60$) & $+15.58$ ($[+5.24, +25.60]$; $0.0022$) & $+17.98$ ($[+9.18, +26.45]$; $2.8{\times}10^{-5}$) \\
    \midrule
    Unified vs.\ Per-Task ($n{=}100$) & \multicolumn{2}{l}{$\Delta\text{Prog.}{=}-1.87$ ($[-7.33, +3.66]$, $p{=}0.594$, $33$W/$33$L/$34$T); $\Delta\text{SR}{=}-2.0$\,pp ($p{=}0.804$)} \\
    \bottomrule
  \end{tabular}
\end{table}

\begin{table}[htbp]
  \caption{Runtime telemetry of \textbf{PreAct (Unified)} across the five core tasks ($20$ episodes per task; $0$ unrecovered API errors across $2{,}269$ total LLM planning turns).}
  \label{tab:app_runtime}
  \centering
  \small
  \setlength{\tabcolsep}{4.2pt}
  \begin{tabular}{lrrrrr}
    \toprule
    Task & Mean Steps (Limit) & Turns / Ep. & Queries / Ep. & Refined / Queries ($20$-ep) & Turn Diagnostics / Ep. \\
    \midrule
    Deposit Coin    & 248.8 ($300$)   & 22.40 & 1.85 & 9 / 37  & 9.10 \\
    Sweep Blocks    & 970.3 ($1{,}000$) & 20.80 & 0.35 & 0 / 7   & 10.95 \\
    Plug Charger    & 377.8 ($400$)   & 23.20 & 1.80 & 20 / 36 & 8.80 \\
    Fill Egg Holder & 668.8 ($700$)   & 28.95 & 0.90 & 1 / 18  & 10.45 \\
    Insert Key      & 280.7 ($300$)   & 18.10 & 1.80 & 6 / 36  & 5.40 \\
    \midrule
    \textbf{Total / Mean} & ---       & 22.69 & 1.34 & 36 / 134 ($26.9\%$) & 8.94 \\
    \bottomrule
  \end{tabular}
\end{table}

\begin{table}[htbp]
  \caption{Complete paired statistics for the controlled tool ablation (\textbf{w/ PreAct} vs.\ \textbf{w/o PreAct}) across held-out and additional unseen tasks ($10$ paired layouts per task; $10{,}000$ paired bootstraps; $0$ unrecovered API errors).}
  \label{tab:app_causal_full}
  \centering
  \resizebox{\textwidth}{!}{%
  \small
  \setlength{\tabcolsep}{3.6pt}
  \begin{tabular}{lccccp{4.8cm}}
    \toprule
    Unseen Task Cohort ($n$ paired layouts) & \textbf{w/ PreAct} (SR / Prog.) & w/o PreAct (SR / Prog.) & $\Delta$SR [95\% CI] & $\Delta$Prog.\ [95\% CI] & Query \& Interaction Profile \\
    \midrule
    Plug Charger$^{\dagger}$ ($10$, held-out)  & \textbf{20.0 / 54.76} & 0.0 / 41.22   & $+20.0$ $[0, +50]$    & $+13.54$ $[-1.05, +30.27]$ & $4$-task model; $2$W/$0$L/$8$T on terminal SR \\
    Deposit Coin$^{\dagger}$ ($10$, held-out)  & \textbf{60.0 / 55.00} & 30.0 / 40.00  & $+30.0$ $[-10, +70]$  & $+15.00$ $[-10.0, +35.0]$  & $4$-task model w/ scale aug.; $4$W/$1$L/$5$T on SR \\
    Fill Pen Holder ($10$, novel)              & 0.0 / \textbf{21.00}  & 0.0 / 7.50    & $0.0$                 & $\mathbf{+13.50}$ $[+6.0, +20.5]$ & Wilcoxon $p{=}0.020$; $8$W/$1$L/$1$T ($7/8$ wins active query) \\
    Stack Bowls ($10$, novel)                  & \textbf{90.0 / 91.50} & 80.0 / 83.00  & $+10.0$ $[-20, +40]$  & $+8.50$ $[-17.5, +34.5]$   & $5$-task model; $2/2$ wins issue active grasp queries \\
    \textbf{Contact-Intensive Pooled ($40$)}   & \textbf{42.5 / 55.57} & 27.5 / 42.93  & $\mathbf{+15.0}$      & $\mathbf{+12.64}$          & Gains across all $4$ unseen contact-rich tasks \\
    \midrule
    Swap Blocks ($10$, collision-free)         & 60.0 / 60.00          & \textbf{100.0 / 100.0} & $-40.0$ $[-70, -10]$ & $-40.00$ $[-70.0, -10.0]$ & $3/4$ losses issue $0$ active queries \\
    Build Tower ($10$, collision-free)         & 0.0 / 18.00           & \textbf{30.0 / 45.00}  & $-30.0$ $[-60, 0]$   & $-27.00$ $[-56.0, -2.0]$  & $4/4$ losses $0$ refinements ($17.3$ turn diagnostics/ep) \\
    \textbf{Collision-Free Pooled ($20$)}      & 30.0 / 39.00          & \textbf{65.0 / 72.50}  & $-35.0$              & $-33.50$                   & Across $4$ novel tasks: $9/11$ wins vs.\ $3/10$ losses query actively \\
    \bottomrule
  \end{tabular}%
  }
\end{table}

\section{Action Sensitivity and Multi-Task Robot Scaling}
\label{app:offline}

\paragraph{Per-task counterfactual action discrimination.}
To evaluate whether PreAct remains sensitive to candidate actions rather than collapsing to history extrapolation (\cref{sec:exp_scaling}), we evaluate $2{,}860$ held-out test segments from unseen layouts of the five core tasks (\emph{Deposit Coin}: $127$; \emph{Sweep Blocks}: $987$; \emph{Plug Charger}: $526$; \emph{Fill Egg Holder}: $474$; \emph{Insert Key}: $746$).
On pairs where a relative tool-frame trajectory transplanted from another episode of the same task produces a ground-truth force change exceeding $0.40$\,N (splitting ties $50/50$), \textbf{Action Discrimination (\%)} measures how often predicted forces match realized forces more closely under the actually executed action than under the mismatched action ($50.0\%$ for any action-blind predictor).
\cref{tab:app_core_offline} shows that our single unified five-task model reaches $92.1\%$ macro-average discrimination ($1.072$\,N force MAE), while expanding unified post-training to $12$ tasks further lowers core-task force error to $0.984$\,N and raises macro-average discrimination to $95.0\%$.

\begin{table}[htbp]
  \caption{Per-task force prediction error (MAE, N) and counterfactual action discrimination (\%) across $2{,}860$ held-out unseen-layout segments of the five core tasks ($50.0\%$: action-blind history-extrapolation baseline).}
  \label{tab:app_core_offline}
  \centering
  \small
  \setlength{\tabcolsep}{6pt}
  \begin{tabular}{lrcccc}
    \toprule
    & & \multicolumn{2}{c}{Force Error (MAE, N) $\downarrow$} & \multicolumn{2}{c}{Action Discrimination (\%) $\uparrow$} \\
    \cmidrule(lr){3-4}\cmidrule(lr){5-6}
    Core Task & Segments & Unified ($5$-Task) & Unified ($12$-Task) & Unified ($5$-Task) & Unified ($12$-Task) \\
    \midrule
    Deposit Coin    & $127$ & 0.868 & \textbf{0.640} & 94.4 & \textbf{95.2} \\
    Sweep Blocks    & $987$ & 1.448 & \textbf{1.368} & 93.7 & \textbf{94.8} \\
    Plug Charger    & $526$ & 0.341 & \textbf{0.292} & \textbf{99.1} & 98.3 \\
    Fill Egg Holder & $474$ & 2.212 & \textbf{2.140} & 78.5 & \textbf{89.7} \\
    Insert Key      & $746$ & 0.492 & \textbf{0.481} & 94.9 & \textbf{97.2} \\
    \midrule
    \textbf{Macro Average} & $2{,}860$ & 1.072 & \textbf{0.984} & 92.1 & \textbf{95.0} \\
    \emph{Per-Task Specialists ($5$ models)} & $2{,}860$ & \multicolumn{2}{c}{\emph{1.129}} & \multicolumn{2}{c}{\emph{94.5}} \\
    \bottomrule
  \end{tabular}
\end{table}

\paragraph{12-task training cohort and zero-leakage verification.}
To study multi-task scaling at fixed model capacity, we combine the frozen five-task split ($1{,}523$ clean episodes: $1{,}114$ train / $216$ val / $193$ test; $16{,}924$ / $3{,}271$ / $2{,}860$ segments, spanning both successful executions and informative contact failures) with seven additional force-recorded RoboDojo tasks ($602$ clean episodes filtered from $692$ raw recordings: $512$ train / $90$ val): \emph{Insert Tubes} ($85/15$), \emph{Cover Blocks} ($84/15$), \emph{Play Stacking Toy} ($58/10$), \emph{Sort Nesting Dolls} ($75/13$), \emph{Pour Balls into Vase} ($71/13$), \emph{Put Bottles into Dustbin} ($54/9$), and \emph{Press by Number} ($85/15$).
Five tasks remain strictly unseen for evaluation ($412$ clean episodes filtered from $477$ raw recordings; $8{,}202$ segments): \emph{Stack Bowls} ($95$ eps, $1{,}870$ segments), \emph{Build Tower} ($99$, $1{,}980$), \emph{Fill Pen Holder} ($82$, $1{,}640$), \emph{Swap Blocks} ($50$, $998$), and \emph{Stack Blocks} ($86$, $1{,}714$).
Automated auditing across all $1{,}169$ newly indexed raw HDF5 recordings ($692 + 477$) together with the $1{,}523$ core-task episodes ($2{,}537$ clean episodes total) confirms zero episode, recording-hash, or scene-layout overlaps between training/validation splits and any unseen or closed-loop evaluation set.

\begin{figure}[htbp]
  \centering
  \includegraphics[width=0.92\textwidth]{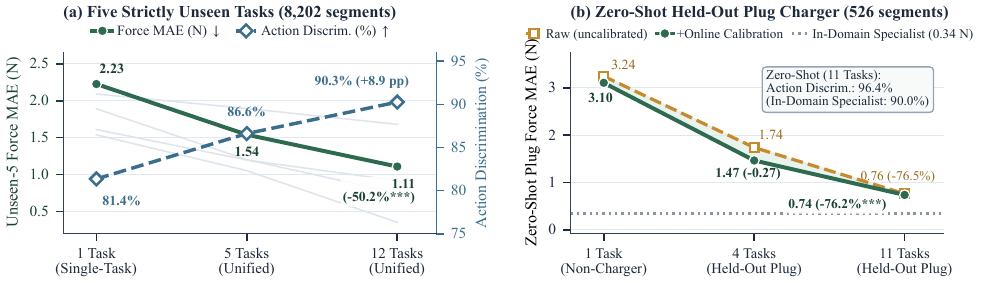}
  \caption{\textbf{Multi-task robot post-training scaling} under verified zero-leakage splits.
  \textbf{(a)} Expanding unified post-training from $1$ to $5$ to $12$ robot tasks monotonically improves all five strictly unseen tasks ($412$ episodes, $8{,}202$ segments): Force MAE drops by $50.2\%$ and counterfactual action discrimination rises from $81.4\%$ to $90.3\%$ ($^{***}\,p < 0.0005$).
  \textbf{(b)} Zero-shot held-out \emph{Plug Charger} ($1 \to 4 \to 11$ non-charger training tasks, $526$ segments): raw force MAE drops by $76.5\%$ ($3.24 \to 0.76$\,N) and calibrated MAE drops by $76.2\%$ ($3.10 \to 0.74$\,N), while zero-shot action discrimination ($96.4\%$) surpasses the single-task in-domain specialist ($90.0\%$).}
  \label{fig:app_scaling}
\end{figure}

\begin{table}[htbp]
  \caption{Multi-task scaling on five strictly unseen tasks ($412$ episodes, $8{,}202$ segments). Table entries report segment micro-averages per task and macro-averaged across tasks; $2{,}000$-resample episode-level paired bootstrap ($12$-task vs.\ $5$-task) confirms $-0.430$\,N MAE ($95\%$ CI $[-0.464, -0.395]$, $p < 0.0005$).}
  \label{tab:app_scaling_unseen}
  \centering
  \small
  \begin{tabular}{lccc}
    \toprule
    Training Task Diversity (Unseen-5 Macro) & Force MAE Raw (N) $\downarrow$ & Force MAE +Calib.\ (N) $\downarrow$ & Action Discrimination (\%) $\uparrow$ \\
    \midrule
    $1$ Task ($5$ Single-Task Models, Mean) & 2.226 & 2.176 & 81.4 \\
    $5$ Tasks (Unified Model)               & 1.540 & 1.529 & 86.6 \\
    \textbf{$12$ Tasks (Unified Model)}     & \textbf{1.109} & \textbf{1.118} & \textbf{90.3} \\
    \midrule
    \multicolumn{4}{l}{\emph{Per-task unseen raw Force MAE ($1 \to 5 \to 12$ training tasks, N):}} \\
    \multicolumn{4}{l}{Stack Bowls: $1.610{\to}1.197{\to}\mathbf{0.916}$ \quad Build Tower: $1.891{\to}1.202{\to}\mathbf{0.750}$ \quad Fill Pen Holder: $4.002{\to}2.353{\to}\mathbf{1.846}$} \\
    \multicolumn{4}{l}{Swap Blocks: $2.091{\to}1.895{\to}\mathbf{1.680}$ \quad Stack Blocks: $1.538{\to}1.053{\to}\mathbf{0.354}$} \\
    \bottomrule
  \end{tabular}
\end{table}

\begin{table}[htbp]
  \caption{Zero-shot held-out \emph{Plug Charger} scaling ($526$ held-out segments across $30$ test trajectories) versus in-domain references. Segment micro-averages are shown; $2{,}000$-resample episode-level paired bootstrap ($11$-task vs.\ $4$-task) yields $-0.859$\,N raw MAE ($[-1.074, -0.600]$) and $-0.638$\,N calibrated MAE ($[-0.816, -0.432]$), both $p < 0.0005$.}
  \label{tab:app_scaling_loto}
  \centering
  \small
  \begin{tabular}{lccc}
    \toprule
    Training Configuration (\emph{Plug Charger} Test) & Force MAE Raw (N) $\downarrow$ & Force MAE +Calib.\ (N) $\downarrow$ & Action Discrimination (\%) $\uparrow$ \\
    \midrule
    $1$ Task ($4$ Non-Charger Specialists, Mean) & 3.243 & 3.104 & 84.5 \\
    $4$ Tasks (Held-Out \emph{Plug Charger})     & 1.739 & 1.465 & 89.4 \\
    \textbf{$11$ Tasks (Held-Out \emph{Plug Charger})} & \textbf{0.763} & \textbf{0.738} & \textbf{96.4} \\
    \midrule
    \emph{In-Domain Specialist ($1$ Task)}       & \emph{0.343} & \emph{0.336} & \emph{90.0} \\
    \emph{In-Domain Unified ($12$ Tasks)}        & \emph{0.309} & \emph{0.302} & \emph{96.0} \\
    \bottomrule
  \end{tabular}
\end{table}

\section{Human Visuo-Tactile Pre-training Study}
\label{app:pretrain}

\paragraph{Dataset curation and decontaminated scaling benchmark.}
Our wearable human capture platform records synchronized egocentric stereo RGB video, 3D hand poses, and wrist-sEMG signals calibrated to five-finger contact forces across consenting participants, with all released recordings de-identified prior to distribution.
While full-scale pre-training leverages our $1{,}000$\,h human visuo-tactile corpus, we evaluate controlled scaling laws across geometrically spaced checkpoints ($5.5$\,h, $20$\,h, $100$\,h, and $500$\,h) on a multi-source test benchmark containing $262{,}969$ segments across $16$ recording sources.
Removing all trajectories overlapping any historical training manifest ($105{,}522$ segments) yields $157{,}447$ strictly decontaminated evaluation segments (\cref{tab:app_scaling}).

\begin{table}[htbp]
  \caption{Human five-finger force forecasting error (mN) across geometrically spaced pre-training scales on the $157{,}447$-segment decontaminated test set ($30$\,Hz; $15$-step $= 500$\,ms, first-$3 = 100$\,ms).}
  \label{tab:app_scaling}
  \centering
  \small
  \begin{tabular}{lrrrr}
    \toprule
    Conditioning Modality & Pre-training Scale & 15-step MAE & 15-step RMSE & First-3 MAE / RMSE \\
    \midrule
    \texttt{video-only}  & 5.5\,h & 434.66 & 775.80 & 433.73 / 773.70 \\
    \texttt{video-only}  & 20\,h  & 436.71 & 767.59 & 435.64 / 765.91 \\
    \texttt{video-only}  & 100\,h & 429.78 & 731.59 & 428.95 / 729.64 \\
    \texttt{video-only}  & 500\,h & \textbf{425.06} & \textbf{714.15} & \textbf{423.87} / \textbf{712.15} \\
    \midrule
    \texttt{video+force} & 5.5\,h & 265.46 & 514.94 & 138.98 / 256.88 \\
    \texttt{video+force} & 20\,h  & 258.79 & 489.74 & 132.30 / 246.86 \\
    \texttt{video+force} & 100\,h & 254.80 & 473.69 & 118.17 / 231.01 \\
    \texttt{video+force} & 500\,h & \textbf{241.08} & \textbf{455.74} & \textbf{114.12} / \textbf{222.11} \\
    \bottomrule
  \end{tabular}
\end{table}

\paragraph{Comparison against persistence and latent dynamics verification.}
On the full $16$-source human benchmark ($262{,}969$ segments), the $500$\,h \texttt{video+force} forecaster achieves $246.20$\,mN MAE and $474.08$\,mN RMSE compared with $266.73$\,mN and $545.38$\,mN for zero-order force persistence ($-7.7\%$ MAE, $-13.1\%$ RMSE).
On $36{,}944$ held-out test segments from the $20$\,h paired wrist-motion split, our action-conditioned latent dynamics model preserves base forecasting accuracy under zero action shift ($\Delta\mathbf{a}_{\text{hand}}{=}\mathbf{0}$: force MAE $230.91 \to 230.75$\,mN, contact F1 $87.82\% \to 87.85\%$) and achieves $40.5\%$ top-1 accuracy in $8$-way action-to-latent retrieval ($12.5\%$ random chance; mean reciprocal rank $0.616$).
Because passive human hand tracking exhibits centimeter-scale motion variance and lacks millimeter robot tool kinematics, transferring these priors through URDF tool-frame post-training (\cref{sec:posttrain}) is essential for sub-millimeter insertion ranking.

\section{Physical Dual-Arm Robot Setup}
\label{app:real}

\begin{itemize}[leftmargin=*,itemsep=1pt,topsep=2pt]
  \item \textbf{Hardware platform:} Physical dual-arm robot outfitted with five-finger LinkerHand~L25 dexterous hands providing ten integrated finger-force sensing channels ($C{=}10$), paired with calibrated head and dual-wrist RGB cameras.
  \item \textbf{Evaluated task:} Physical \emph{Plug Charger} insertion (\cref{fig:teaser}), requiring the robot to grasp an unfixed charger plug and seat its two metal prongs into a tight AC socket.
  \item \textbf{Cross-morphology post-training:} $100$ real-world trajectories (including both successful insertions and faceplate contact stalls) post-trained using the objective of \cref{sec:posttrain} with ten-channel finger-force adapters (\cref{tab:app_hparams}).
  \item \textbf{Evaluation protocol:} $10$ paired closed-loop trials per method (\textbf{Agent-RGB} and \textbf{PreAct}) from matched initial charger and socket poses, scored by full physical prong seating.
  \item \textbf{Failure mode analysis:} Remaining PreAct failures occur primarily when an initial grasp places the charger body at a large rotational tilt exceeding the local wrist perturbation radius during socket engagement.
\end{itemize}

\end{document}